%% file: acl_latex.tex
\documentclass[11pt]{article}

\usepackage[preprint]{acl}

\usepackage{times}
\usepackage{latexsym}
\usepackage{booktabs}
\usepackage{amssymb}
\usepackage{amsmath}
\usepackage{circuitikz}
\usepackage[dvipsnames]{xcolor}

\usepackage[T1]{fontenc}

\usepackage[utf8]{inputenc}

\usepackage{microtype}

\usepackage{inconsolata}

\usepackage{graphicx}

\title{Label-Free Crosslingual Alignment for Visual Question Answering}

\author{Michael Ginn${ }^{1}$\thanks{Work completed during an internship at Amazon.} \quad Woojeh Chung${ }^{2}$ \quad Shamik Roy${ }^{2}$ \\ \textbf{Tanya Shourya}${ }^{2}$ \quad \textbf{Rashmi Gangadharaiah}${ }^{2}$ \\
  ${ }^{1}$University of Colorado \quad ${ }^{2}$Amazon Web Services \\
  \texttt{michael.ginn@colorado.edu}\quad \texttt{woojeh@amazon.com}}

\begin{document}
\maketitle
\begin{abstract}
Vision-language models show crosslingual disparities on visual question answering (VQA) tasks, even when the model is allowed to reason in a high-resource language like English. We find that these disparities are largely predicted by differences in hidden-state representations of image tokens when conditioned on a prompt in a particular language. 

We propose \textbf{Latent Image Alignment} (\textbf{LIA}), a simple intervention that explicitly aligns image token hidden states across languages to facilitate crosslingual transfer, without requiring gold labels. Specifically, we align hidden states for eight low-resource languages to match those of three high-resource languages  (English, Chinese, Russian). We find that LIA is highly effective, improving VQA accuracy by an average of 5.9 pp across four datasets and three model sizes, with improvements up to 28 pp for the lowest-resource language. Furthermore, we find that LIA generalizes to four held-out languages, improving accuracy by an average of 2.9 pp.
\end{abstract}

\section{Introduction}
\input{figures/method_figure_vertical}
\textit{Large language models (LLMs)}, trained mostly on data in English and a few other high-resource languages, tend to perform worse across a wide variety of tasks when prompted in a lower-resource language \citep{ghosh-etal-2025-survey}. This disparity extends to \textit{vision-language models (VLMs)}, which perform worse in lower-resource languages at \textit{visual question answering (VQA)}  \citep{pfeiffer-etal-2022-xgqa,zhang2023m3exam,torrescamps2026m3kangevaluatingmultilingualmultimodal,moraitaki2026disparitiesnegationunderstandinglanguages}. The ideal solution is to train on multilingual, multimodal datasets \citep{futeral-etal-2025-moscar,dash2025ayavisionadvancingfrontier}, but collecting this data is infeasible or prohibitively expensive for many low-resource languages. 

 Instead, capabilities in lower-resource languages are primarily acquired via \textit{crosslingual transfer} from higher-resource languages, which occurs when there is \textit{crosslingual alignment} at some representational level \citep{Cao2020Multilingual,gaschi-etal-2023-exploring}. In language models, this alignment happens at intermediate transformer layers, where \textbf{latents} (a.k.a. hidden states) carry semantic content but little language-specific information \citep{wendler-etal-2024-llamas,tang-etal-2024-language}.

With VLMs, a second type of alignment is crucial to visual understanding: \textit{crossmodal alignment}, where representations output from a vision encoder are converted into linguistic representations in the transformer-based language model. This alignment also happens in the intermediate layers \citep{venhoff2025visualrepresentationsmaplanguage}, but crucially, image-language alignment matures at later layers than crosslingual alignment, and thus image token latents lose out on potential crosslingual transfer \citep{du2026why}.

In this work, we first present evidence that crosslingual alignment of image token latents is highly predictive of downstream performance, even when the model is allowed to reason about the problem in a high-resource language like English (\S \ref{sec:pilot}). Then, we propose a simple intervention, which we dub \textbf{Latent Image Alignment (LIA)}, that explicitly performs crosslingual alignment on these latents (\S \ref{sec:method} and \autoref{fig:method}), using a few high-resource languages (English, Chinese, Russian) as an anchor. The method is \textit{label-free}, requiring only VQA prompts (but not answers), which reduces the cost of creating datasets. We find that LIA improves VQA accuracy across a sample of eight languages varying in resourcedness by an average of 5.9 pp across four datasets and three Qwen models, with improvements up to 28 pp for the lowest-resource language (\S \ref{sec:results}). LIA consistently outperforms existing label-free methods such as SDRRL across datasets and models \citep{zhang-etal-2024-enhancing-multilingual}. LIA is highly compute-efficient, requiring less than half the number of FLOPs as the best baseline method. Furthermore, we find that our alignment procedure generalizes to unseen languages, improving accuracy on four held-out languages by an average of 2.9 pp. 

\section{Related Work}

\subsection{Crosslingual Alignment}
Facilitating crosslingual transfer via intentional crosslingual alignment is a pervasive idea in multilingual NLP, and a form of \textit{self-distillation}. Prior work has performed this alignment on word embeddings/hidden states \citep{zhao-etal-2021-inducing,wen-yi-mimno-2023-hyperpolyglot,schuster-etal-2019-cross,mahmoud-etal-2026-improving}, sentence embeddings \citep{reimers-gurevych-2020-making,li-etal-2022-multi-level,zhang-etal-2025-shifcon}, output distributions \citep{sun-etal-2020-knowledge-distillation,zhao-etal-2024-mitigating}, and reasoning chains \citep{she-etal-2024-mapo,faisal2025aligningmultilingualreasoningverifiable,ranaldi-pucci-2025-multilingual,liu2026crosslingualonpolicyselfdistillationmultilingual}. Like many of these works, we perform alignment on latent representations; however, to the best of our knowledge, we are the first to perform crosslingual alignment on image token latents. 

Other approaches encourage crosslingual transfer indirectly by training on translated English data, including full labeled examples \citep{lai-nissim-2024-mcot,geigle-etal-2024-mblip,viveiros2025towervisionunderstandingimprovingmultilinguality} or the model's own outputs when prompted in English \citep{zhang-etal-2024-enhancing-multilingual}. Still other work seeks to fully remove language-specific information from latent representations, rather than aligning to a high-resource language \citep{yang-etal-2021-simple}.

\subsection{Image Token Representations}
For small VLMs and reasoning-based VQA, \textit{perception} is generally more of a bottleneck than reasoning, and thus image latent representations are highly important \citep{endo2026downscalingintelligenceexploringperception}. Crucially, \citet{venhoff2025visualrepresentationsmaplanguage} find that image token latents gradually align with language representations over transformer layers, suggesting that there is a risk of misalignment between text and image representations in earlier layers. Furthermore, \citet{du2026why} confirm this risk in a multilingual setting: crosslingual representational alignment occurs at earlier layers than visual alignment, an issue they call \textbf{modality asynchrony}, which impedes crosslingual transfer. They address this issue by training early-layer image latents to match those of a strong external vision model, thus providing semantic information in the crucial crosslingual alignment window. Motivated by this same issue, we take a different approach (which does not require an external model), re-aligning image latents at later layers.

\section{Latent Image Alignment (LIA)}
\label{sec:method}

We propose Latent Image Alignment (LIA), a label-free training intervention that aligns image token hidden states (latents) for prompts in lower-resource languages with those for prompts in higher-resource languages. We first motivate image latents as an alignment target in Section \ref{sec:motivation}, then define the LIA objective and its key design choices in Section \ref{sec:lia}.

\subsection{Motivation}\label{sec:motivation}
Image token latents are an appealing alignment target for a variety of reasons. First, we found in a preliminary correlational analysis (\autoref{sec:pilot}) that these latents are predictive of final answer similarity across languages. If this effect is causal, then aligning latents from a lower-resource language to a higher-resource language should result in the former producing similar answers to the latter.

Second, in this analysis, the reasoning language is held constant, and therefore crosslingual disparities must be primarily caused by differences in perception and comprehension, not reasoning. Aligning image latents directly targets the perception step, rather than supervising reasoning behavior. Meanwhile, methods such as \citet{tran_Nguyen_2026} that perform finetuning on RL-trained reasoning models (using English reasoning traces) risk destabilizing model behavior \citep{uemura2026learningoverwritingtheoryselfdistillation}, and provide relatively indirect supervision for the perception step.

Third, other prior work has aligned textual token latents across languages \citep{reimers-gurevych-2020-making}. However, as each language needs a different number of tokens to represent the same prompt, these methods must use the mean-pooled latent, the last-token latent, or some other aggregation that reduces the training signal. Furthermore, aligning textual representations risks erasing language-specific features and causing \textit{language confusion} \citep{lopo-etal-2025-language}. In contrast, image tokens are identical across languages, allowing one-to-one alignment, and we conjecture that image latents can be relatively language-agnostic at intermediate layers. We therefore propose to directly align image latents across languages.

\subsection{Method}\label{sec:lia}

Building on our observations, we propose a simple training intervention, which we call Latent Image Alignment (LIA), that makes image latents for weaker languages similar to those of stronger languages. A visual overview is given in \autoref{fig:method}. In summary, \textbf{we maximize the cosine similarity of latents/hidden states corresponding to the same image tokens in a source and target language.} Because the image is shared across languages, this yields a dense, per-token training signal without requiring gold labels.

Formally, let $c_1\cdots c_N$ be the tokens of the question in a dominant language like English, which we refer to as a \textbf{source language}, and let $c'_1\cdots c'_M$ be the tokens of the same question in a weaker \textbf{target language}. Then, let $t_1\cdots t_T$ be the tokens of the image, which follow the question in the prompt. Note that the prompt is not necessarily the same number of tokens between languages, but the image is always the same. Since attention is causal, the image latents are thus conditioned on the question, and any difference between them across languages reflects how the model perceives the image under each prompt language.

Let $z^{(l)}_1\cdots z^{(l)}_T$ be the latents/hidden states for the source language image tokens, obtained by passing the tokens through the first $l$ transformer layers $f^{(1)},\dots,f^{(l)}$. In the visual example, we select $l=2$ and obtain the latents as follows:
$$z^{(2)}_1\cdots z^{(2)}_T = f^{(2)}(f^{(1)}(c_1\cdots c_N,t_1\cdots t_T))$$
Furthermore, we compute in the same way the latents $z'^{(l)}_1\cdots z'^{(l)}_T$ for the image tokens conditioned on the target language prompt. We choose an intermediate layer $l$ so that alignment occurs while latents are relatively language-agnostic \citep{venhoff2025visualrepresentationsmaplanguage}, before crossmodal alignment completes.

Finally, we define the loss as the (inverse) mean cosine similarity between each pair of image tokens. The source latents are frozen, so only the target latents receive gradients, pulling the target language representations toward the stronger source language without altering the latter: 
$$ \mathcal{L}_{LIA} = 1-\frac{1}{T} \sum_t \frac{\text{StopGrad}(z^{(l)}_t) \cdot z'^{(l)}_t}{\Vert \text{StopGrad}(z^{(l)}_t) \rVert \lVert z'^{(l)}_t \rVert}$$

In practice, we compute this loss for multiple source and target languages at once, taking the mean over all combinations. Throughout our experiments, we select English, Chinese, and Russian as source languages, languages at the highest levels of the resourcedness spectrum \citep{joshi-etal-2020-state} which are often among the best-performing languages for VQA tasks \citep{schneider-sitaram-2024-m5,moraitaki2026disparitiesnegationunderstandinglanguages}. Notably, LIA requires only prompts, not answers or reasoning rollouts, making it both label-free and compute-efficient (Section \ref{sec:results}).

\section{Experimental Setting}
\label{sec:experimental_setting}
\subsection{Datasets}
We test our method on four VQA datasets, covering four domains which often require visual reasoning. \textbf{MATH-Vision} \citep{NEURIPS2024_ad0edc7d} includes 3,040 mathematical reasoning questions grounded on images. Roughly half of these questions are multiple-choice, and the other half expect short, LaTeX-formatted mathematical expressions. \textbf{ScienceQA} \citep{lu2022learn} has roughly 21,000 scientific visual reasoning questions, all multiple-choice; we subsample to 4,096 questions so as to have a similar training size as the other three datasets. \textbf{AI2D} \citep{10.1007/978-3-319-46493-0_15} has 3,088 elementary-level multiple-choice questions that require reasoning about a diagram. \textbf{ChartQAPro} \citep{masry-etal-2025-chartqapro} is a difficult chart-based VQA benchmark with 1,637 questions (after filtering to those with a single answer), which include multiple-choice, true/false, and open-ended short response questions.


We split each dataset 80/20 into train and test sets, summarized in \autoref{tab:splits}. 10\% of the train split is used as a validation set to select the best model over learning rates. So that ScienceQA does not dominate the training dataset, we upsample the other three datasets to 3,276 training examples. 

\begin{table}[tb]
\small
    \centering
    \begin{tabular}{l | c c}
    \toprule
        Dataset & \# Train & \# Test \\
        \midrule
        MATH-Vision & 2,432 & 608 \\
        ScienceQA & 3,276 & 820 \\
        AI2D & 2,470 & 618 \\
        ChartQAPro & 1,309 & 328\\
         \bottomrule
    \end{tabular}
    \caption{Dataset splits}
    \label{tab:splits}
\end{table}


For all four datasets, we perform machine translation using a strong ensemble of models to provide coverage over \textbf{fifteen languages} in addition to English. We selected the set of languages (\autoref{tab:languages}) from the index in \citet{joshi-etal-2020-state}, aiming to cover all five resource levels defined in \citet{joshi-etal-2020-state}. Unavoidably, automatic MT risks introducing translation error, which can worsen low-resource language performance; however, we leverage much stronger translation models than the models being trained. We discuss our translation process in \autoref{sec:data_appendix}.

\subsection{Models}
The majority of our experiments use the \textbf{Qwen 3.5} family, specifically the 2B, 4B, and 9B parameter models, which are among the strongest open-source VLMs with reasoning capabilities \citep{qwenteam2026qwen35omnitechnicalreport}. In addition, we include a model of a different family: Gemma 4 E2B \citep{gemmateam2026gemma4technicalreport}. We train models via a low-rank adapter (LoRA) with $r=64$ and $\alpha=128$ that targets all projections in the standard attention modules, but not Qwen's linear attention layers \citep{hu2022lora}.

\subsection{Evaluation}
We evaluate models in \textbf{thinking} mode. We allow the model to reason for a maximum of 4,096 tokens. Following previous studies, we force the model to stop thinking and emit an answer by appending a transition phase (\textit{"Considering the limited time of the user..."}) to the reasoning trace \citep{yang2025qwen3technicalreport}. Generation is performed at the recommended Qwen 3.5 settings: top-p of 0.95, top-k of 20, and 0.6 temperature. We allow the model to reason in whatever language it chooses; while some prior work (e.g., \citealp{liu2026crosslingualonpolicyselfdistillationmultilingual}) forces reasoning in the prompt language for interpretability, this generally hurts performance, so we chose to control this factor and thus isolate the crosslingual disparity caused by image/prompt understanding.

For multiple-choice questions, we use constrained decoding at the answer position to limit answer choices to the allowed options (typically letters \textit{A-D} or \textit{A-F}). For the mathematical questions in MATH-Vision which expect short-form LaTeX format answers, we force a valid LaTeX answer by prefixing the answer with '\$'. All other free-response questions are unconstrained, and we do not translate answers . We generate four reasoning chains for each question and report \textsc{Average}@4. 

Across all methods, we use \textbf{Chinese, English, and Russian} as \textcolor{blue}{\textbf{training source languages}}, and train the model on prompts for eight other languages (\textcolor{RedOrange}{\textbf{training target languages}}), summarized in \autoref{tab:languages}. Finally, we hold out the remaining four languages as \textcolor{Green}{\textbf{evaluation-only languages}}, which tests whether the improvements generalize crosslingually.

\subsection{Baselines}
We compare against the following \textbf{label-free} baseline methods.

\paragraph{SDRRL.} The SDRRL method from \citet{zhang-etal-2024-enhancing-multilingual} performs crosslingual distillation by generating answers directly (no reasoning) for prompts in the source languages, replacing the prompt with a target language prompt, and performing logit distillation from the source answer logits to the target answer. 

\paragraph{SDRRL + CoT.} Since our main evaluation uses reasoning, we also use a variant of SDRRL where the source language prompt is used to generate a reasoning trace before generating a final answer. We use a higher generation temperature (1.0) for diversity, omit malformed answers (for free response questions), and perform hard-label distillation on the generated sequence, once again swapping in the target language prompt. As we allow the model to reason in any language, these traces are typically in English or Chinese. We limit reasoning tokens to 1,024, though we ablate this in \S\ref{sec:reasoning_budget_abl}.

\paragraph{Prompt Alignment.} As a direct analog to LIA, this baseline performs distillation on latents for the \textit{text prompt only} at the same intermediate layer as LIA. Unlike images, there is not a one-to-one token correspondence; instead, we use the \textbf{mean-pooled} latent. This baseline is a latent version of \citet{reimers-gurevych-2020-making}.

\paragraph{Translate-Test.} Finally, we perform a simple inference-time intervention, translating the target language prompt into English and generating an answer with the base model \citep{artetxe-etal-2023-revisiting}. While this is often effective, we would prefer to avoid the extra step by incorporating crosslingual capabilities into model weights.

\input{tables/target_reasoning}
\input{tables/heldout_reasoning}

\subsection{Training}
We train on all eight target languages at once, training separate models for each dataset. All training methods use the AdamW optimizer with default settings and gradient norms clipped to 1.0, and we sweep the learning rate over $\{2\text{e-}5,1\text{e-}4,2\text{e-}4\}$ and choose the best model by loss on the held-out validation set. We train all models for 1 epoch. LIA training uses an effective batch size (over ranks and gradient accumulation steps) of 64. Prompt alignment uses the same settings as LIA. While LIA processes all languages per example, the SDRRL methods create separate training instances for each source/target language pair (3 source languages $\times$ 8 targets); therefore, the latter uses an effective batch size of $64\times3\times8=1,536$ for consistency. As SDRRL with reasoning is prone to overfitting, we use a cosine learning rate decay (minimum $1\text{e-}6$) for this setting only.

\section{Results}
\label{sec:results}

\input{tables/gemma_reasoning}


\paragraph{LIA outperforms label-free baselines.}
We report accuracy averaged over four rollouts for the eight training languages and the Qwen models in \autoref{tab:results_targets_reasoning}, with full per-language results in \autoref{sec:full_results_appendix}. We observe that LIA produces clear improvements over the base model, with the smallest model improving the most. LIA is superior to all baselines in nearly every case. The one exception is 4B/9B ChartQAPro, where SDRRL has a slight edge. ChartQAPro is the only dataset with unconstrained free-response questions, which expect English answers, so explicitly distilling the English answer distribution to other languages improves adherence to the correct answer language. LIA is clearly superior to the directly comparable prompt alignment method and SDRRL, providing evidence for the effectiveness of image latents as alignment targets. Furthermore, LIA consistently beats SDRRL+CoT, despite the latter training on actual reasoning rollouts. We additionally compare results from LIA and SDRRL for the Gemma E2B model in \autoref{tab:gemma_results}. We observe that Gemma shows smaller, but still consistent, improvements. 

\begin{figure}[tb!]
    \centering
    \includegraphics[width=\linewidth]{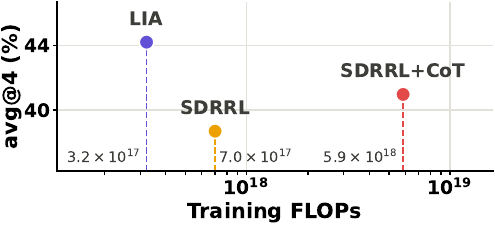}
    \caption{Relationship between estimated training FLOPs and accuracy (reasoning on, Qwen 2B), averaged over all datasets and \textcolor{RedOrange}{\textbf{training target languages}}.}
    \label{fig:flops}
\end{figure}

\begin{figure*}[tb!]
    \centering
    \includegraphics[width=\linewidth]{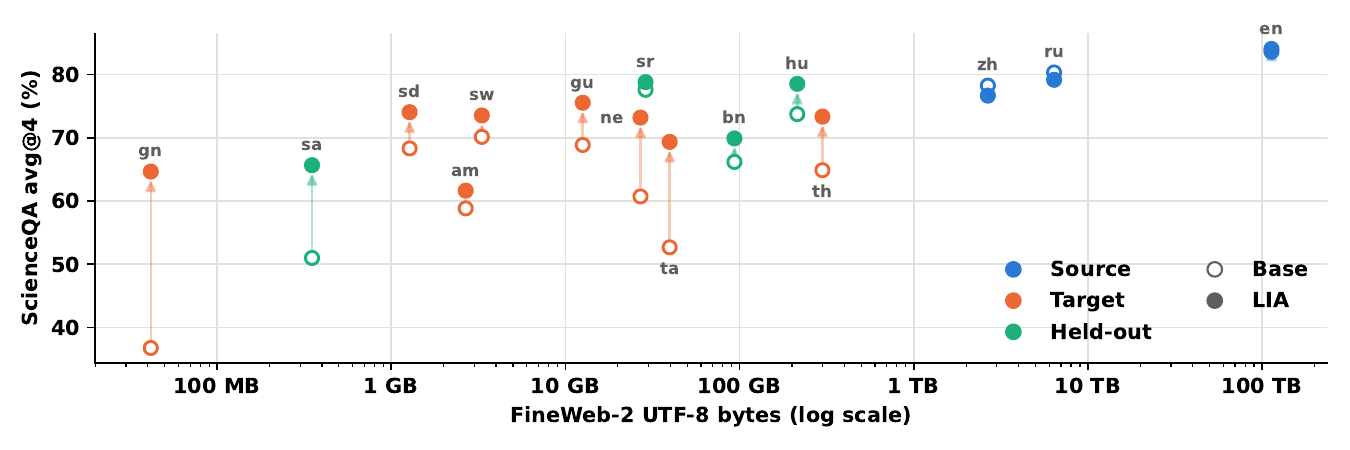}
    \caption{Per-language breakdown for ScienceQA scores before and after LIA with the 2B model and reasoning enabled. Languages are organized by resourcedness, approximated via the log of the number of bytes in FineWeb-2 \citep{penedo2025fineweb2pipelinescale}.}
    \label{fig:scienceqa_lang_breakdown}
\end{figure*}

\paragraph{LIA is more compute-efficient than baselines.} LIA, in addition to achieving superior accuracy, also requires far less compute than comparable baselines, as it does not train on long reasoning rollouts, nor does it even need to materialize the logit distribution. We estimate training FLOPs following Chinchilla \citep{hoffmann2022trainingcomputeoptimallargelanguage}, with modifications for grouped-query attention, linear attention layers, LoRA, and gradient checkpointing. We visualize the relationship between FLOPs and average accuracy for the 2B model in \autoref{fig:flops}. We observe that LIA is about 2X as compute-efficient as SDRRL, as it avoids the costly pass through the output projection. Furthermore, LIA is over 20× as compute-efficient as SDRRL+CoT, which is very expensive due to training on long reasoning rollouts and using $3 \times 8=24$ separate training examples for every pair of source and target languages. Furthermore, if the length of rollout used for SDRRL+CoT is increased, the computational cost increases proportionally.

\paragraph{LIA generalizes to unseen languages.} In \autoref{tab:results_heldout_reasoning}, we report accuracies on the four held-out languages evaluated with reasoning. We observe evidence that LIA can generalize to unseen languages without explicitly training on them, with more benefit to the smaller models. Unsurprisingly, the lifts are smaller than the training target languages, and other methods are much closer or sometimes superior. Nonetheless, this serves as evidence that LIA trains models to form robust, language-agnostic image representations that benefit all languages.

\paragraph{Low-resource languages benefit more.} Next, we visualize a per-language breakdown for ScienceQA in the 2B reasoning setting in \autoref{fig:scienceqa_lang_breakdown}. All target and held-out languages enjoy accuracy improvements of varying sizes. The lowest-resource languages (Guarani [gn] and Sanskrit [sa]) show the largest gains due to their weak baseline performance, while higher-resource languages (Thai [th], Hungarian [hu]) start higher and show smaller improvements. However, this is not an absolute tendency, as the languages between these two extremes have gains of varying magnitudes. In all cases, performance does not  exceed the best source language (English [en]). We also note that the other two source languages, Chinese [zh] and Russian [ru], do slightly worsen; this is presumably a result of drift caused by changing the model parameters and could be remedied by training the source latents to ensure they do not change from the base policy. 

\begin{figure}[tbh!]
    \centering
    \includegraphics[width=\linewidth]{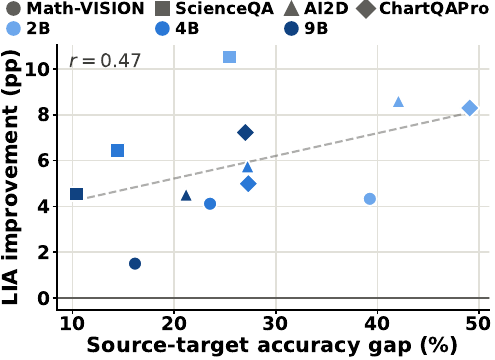}
    \caption{Relationship between the average performance gap between the source and target languages (per the base model) and the average gain in accuracy after LIA (for the target languages).}
    \label{fig:lia_lift_vs_spread}
\end{figure}

\input{tables/target_noreasoning}

\paragraph{Language spread predicts effectiveness.} A key factor that determines the effectiveness of LIA is the spread between the source and target languages---if the base model performs similarly for all languages, there is little room for improvement with LIA. To quantify this, we compute the average normalized gap between baseline performance for our source languages and target languages, $(Acc_{src} - Acc_{tgt}) / Acc_{src}$, for each combination of a model size and dataset. In \autoref{fig:lia_lift_vs_spread}, we show that this gap correlates ($r=0.47$) with the average gain from LIA training for the target languages. Furthermore, our results with Gemma provide additional evidence: Gemma has a much smaller crosslingual disparity than the Qwen models (see \autoref{tab:gemma_qwen_base}), and accordingly sees smaller gains. This trend is intuitive---datasets with a larger crosslingual gap have more room for improvement from alignment-based methods. 


\section{Ablations}

\subsection{Effect of Reasoning Budget}
\label{sec:reasoning_budget_abl}

\begin{figure}[h!]
    \centering
    \includegraphics[width=\linewidth]{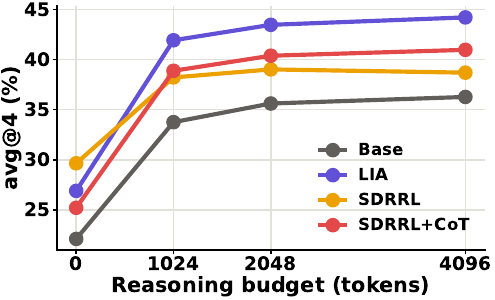}
    \caption{Average accuracy across all datasets and \textcolor{RedOrange}{\textbf{training target languages}} after various training methods, evaluated with varying reasoning budgets.}
    \label{fig:reasoning_budget}
\end{figure}
Our primary results use a reasoning budget of 4,096 tokens. In \autoref{tab:results_targets_noreasoning}, we report accuracies when the model is run \textit{without} reasoning, directly producing an answer. In this setting, LIA still provides reasonable gains over the base model and outperforms all baselines except for SDRRL; this is not surprising as SDRRL directly trains the output logit distribution for prompts without reasoning. 

Additionally, we evaluate the 2B model with budgets of 1,024 and 2,048 tokens for the base setting, LIA, SDRRL, and SDRRL+CoT, and report the average accuracy across datasets and target languages in \autoref{fig:reasoning_budget}. We observe that while SDRRL has an advantage in the no-reasoning setting, this advantage quickly disappears with reasoning. LIA, meanwhile, remains strong across budgets, indicating a robust gain from improved image representations.

\subsection{Effect of Layer Choice}
\begin{figure*}
    \centering
    \includegraphics[width=\linewidth]{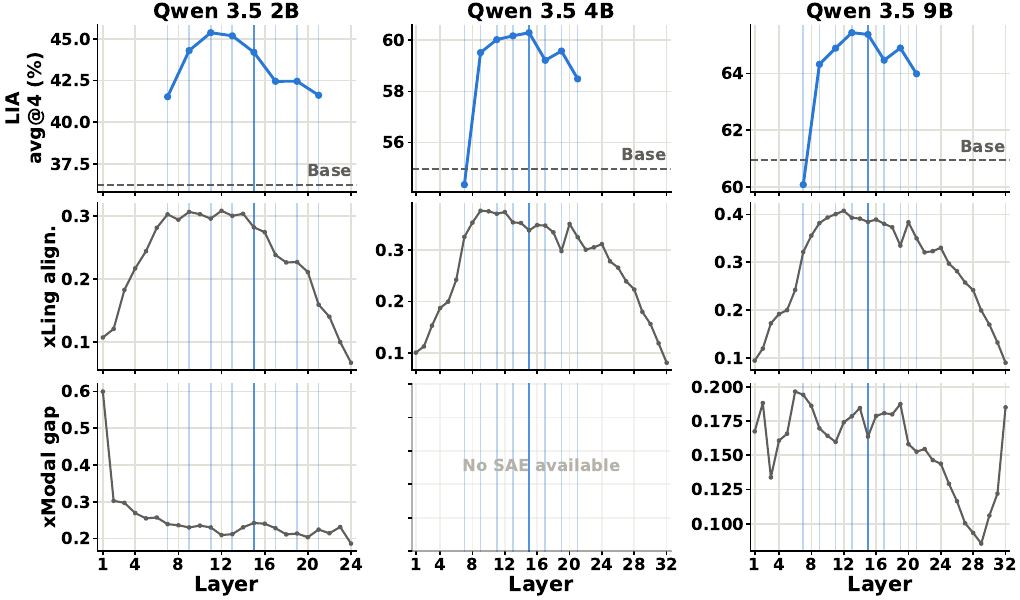}
    \caption{\textbf{Top:} average accuracy on all datasets and \textcolor{RedOrange}{\textbf{training target languages}} after LIA, targeting various intermediate layers. \textbf{Middle:} Crosslingual alignment, measured as the normalized margin between the cosine similarity of parallel sentences and of mismatched sentences. \textbf{Bottom:} Crossmodal gap, the difference between (normalized) reconstruction error for image latents and for text latents. Crosslingual alignment peaks early, while the crossmodal gap gradually decreases through later layers. The solid blue line indicates \textcolor{blue}{layer 15}, used in our main results.}
    \label{fig:lia_layer_abl}
\end{figure*}

The choice of intermediate layer to align is critical and depends on the effects of crosslingual and crossmodal alignment. We initially selected layer 15 following prior work which observed crossmodal alignment occurring around this layer \citep{venhoff2025visualrepresentationsmaplanguage}.\footnote{For models with a similar number of total layers to our Qwen models.} However, now we investigate the effects of this layer choice. Prior work suggests that modality asynchrony is a crucial factor, so we analyze the layers at which crosslingual and crossmodal alignment occur.

To measure crosslingual alignment, we follow \citet{du2026why} and compute crosslingual similarity on text representations. They take the mean-pooled latent $x$ for the textual tokens of a non-English prompt at some layer and the corresponding latent in English $y$, and compute the cosine similarity $\cos(x,y)$. However, this quantity is confounded by changes in average similarity over layers \citep{ethayarajh-2019-contextual}. To control for this, we subtract the similarity of a mismatched pair, which uses the same target language latent, $x$, and an English latent $y'$ from a randomly-selected question. Finally, we normalize by the mismatched pair similarity to compute \textbf{crosslingual alignment}:
$$\textnormal{xLing-Align}(x,y) = \frac{\cos(x, y) - \cos(x, y')}{1-\cos(x,y')}$$
Intuitively, this metric tells us \textit{``how similar are a pair of parallel latents relative to a random pair?"}

To measure crossmodal alignment, we follow the approach of \citet{venhoff2025visualrepresentationsmaplanguage}, which uses a pretrained sparse autoencoder (SAE) on image tokens, claiming that a reduction in the \textit{reconstruction error} of the SAE means that image tokens have been effectively adapted into textual latent space. Given an image latent $z$, the raw reconstruction error is the MSE between the latent and the output of the SAE:
$$||z-SAE(z)||_2^2$$
We make a few modifications. First, we normalize the MSE by the error of predicting the mean, giving the \textit{fraction of variance unexplained (FVU)} \citep{lieberum-etal-2024-gemma,gao2025scaling}:
$$FVU(z)=\frac{||z-SAE(z)||_2^2}{||z-\mu||_2^2}$$
We use the bias of the SAE decoder, $b_{dec}$, as an approximation of the mean. Then, we take the mean FVU over all $T$ image latents and subtract the mean FVU for all $M$ text latents to define a \textbf{crossmodal gap}:
$$\textnormal{xModal-Gap}=\frac{\sum_{i}^T FVU(z_i)}{T} - \frac{\sum_{j}^M FVU(x_j)}{M}$$
Intuitively, this metric answers \textit{``how much harder is it to reconstruct an image latent versus a text latent?"} We use the QwenScope pretrained SAEs for the 2B and 9B models, but leave the 4B model out of the study as no off-the-shelf SAE is available \citep{deng2026qwenscopeturningsparsefeatures}. 

Finally, we run LIA training at various intermediate layers. We plot both alignment metrics and the average accuracy after LIA training in \autoref{fig:lia_layer_abl}. Our findings support prior work \citep{du2026why}: crosslingual alignment peaks early and drops gradually, while the crossmodal gap continues to drop until later layers. Meanwhile, LIA peaks in effectiveness after crosslingual alignment peaks, but before the crossmodal gap has minimized. For the 9B model, while the crossmodal gap does not decrease smoothly, we note that it starts much lower than that of the 2B model, indicating that image latents mature more quickly. This evidence supports the motivating intuition for LIA: interventional alignment works best while latents are relatively language agnostic and image latents have begun to mature into textual representations.

\subsection{Effect of Source Languages}
\input{tables/lia_src_lang_ablation}
Our main experiments used English [en], Chinese [zh], and Russian [ru] as source languages. As the source language is critical to the effectiveness of the method, we run LIA with a few other sets of source languages: English and Chinese, English only, and three random languages from our eval-only set: Bengali [bn], Hungarian [hu], and Sanskrit [sa]. We report average results over all four datasets and the training target languages in \autoref{tab:lia_src_lang_ablation}. Removing Russian and Chinese very slightly reduces the gain from LIA, suggesting that the use of several source languages may slightly reduce error but has diminishing returns. Meanwhile, the use of three low-resource languages drastically reduces gains, with a clear negative effect for the 2B model. These results are not surprising---aligning latents to source languages with weaker VQA performance causes the training languages to be weaker as well.

\subsection{Effect of Reversed Prompt Order}
LIA training requires prompts where the image follows the textual question, since the same image needs to have different latents depending on the prompt language, and causal attention means that an image-first prompt would always have identical latents for the image. Image-last prompts are known to perform worse than image-first prompts \citep{wardle2024imagetextfirstoptimising,abhinandan2026asktwicelooktwice,tan2024ordermattersexploringorder}, and the latter is a more common setup. Therefore, we test the base model and the LIA-trained model with reversed prompt orders and report scores in \autoref{tab:flipped_ablation}. As expected, the base model performs slightly better with the image first. Furthermore, we observe that LIA strongly improves performance in image-first mode, despite never explicitly training these sorts of prompts, an exciting result that suggests LIA's benefits generalize outside of its training conditions.

\input{tables/flipped_ablation}


\section{Conclusion}
Crosslingual disparities are generally driven by imperfect crosslingual transfer. For vision-language models,  modality asynchrony---in which crosslingual alignment occurs at earlier layers than crossmodal alignment---can contribute to this issue. We propose a simple label-free training intervention to explicitly force this alignment by using image token latents as an anchor. Our method substantially improves VQA performance for low-resource languages, offering a scalable path toward strong visual capabilities for the rest of the world's languages.

\section*{Limitations}

Our training and evaluation datasets were created through machine translation, which inevitably introduces translation error and may not reflect the true data distribution of prompts from native speakers \citep{park-etal-2024-translation}. This compromise was necessary due to resource constraints and our goal of covering a large sample of low-resource languages, but it is possible that some of the crosslingual disparity is caused by translation error. However, a number of prior studies have found evidence for the same disparity with verified translations. Furthermore, the use of translated benchmarks is standard in crosslingual VQA research \citep{changpinyo-etal-2023-maxm,torrescamps2026m3kangevaluatingmultilingualmultimodal,r2026multilingualvlmsreasonequally,moraitaki2026disparitiesnegationunderstandinglanguages,gao2026benchmarkingboostingmultilingualcapabilities}.

The datasets used in this work primarily use multiple-choice questions where the desired answer (a single letter) is the same regardless of prompt language. We have not explored the use of LIA on open-ended generation tasks, and we leave this to future work.

The language set used in this work was chosen according to the researchers' prior experience and the accuracy of our translation pipeline in a given language. However, it is neither exhaustive nor fully representative of all regions and typological properties.



\bibliography{custom,anthology-1,anthology-2}

\appendix

\section{Correlational Study}
\label{sec:pilot}

\begin{figure}[b]
    \centering
    \includegraphics[width=\linewidth]{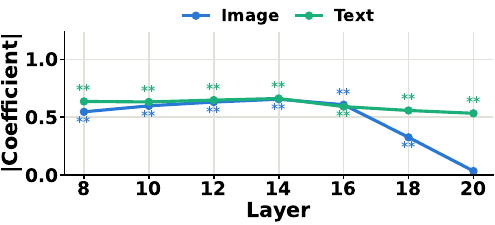}
    \caption{Coefficients for mixed-effects logistic regressions of final answer agreement on similarity between latent representations in the prompt, for the same question in different languages. Regressions are fit using latents from either the textual tokens or image tokens at various intermediate layers. ** indicates $p<0.01$}
    \label{fig:interp}
\end{figure}

When the model's reasoning language is controlled, crosslingual disparities must be caused by variation in the model's ability to comprehend the prompt in each language. We predicted that in a VQA setting, the comprehension disparity also drives differences in image perception, where the model can ``see'' the image better or worse in certain languages. Concretely, for an input where the \textbf{image comes after the prompt}, we hypothesize that differences in the image's contextualized hidden-state representations (latents) would be predictive of the model's final answer, even with extensive reasoning. To test this hypothesis, we collect image latents for the same prompt in a variety of languages and compute cosine similarity between the latents of English and each other language. We generate four reasoning rollouts per prompt and language and select the final answer via majority vote. We use the ScienceQA dataset \citep{lu2022learn} and languages and the Qwen 3.5 2B model \citep{qwenteam2026qwen35omnitechnicalreport} described in \S\ref{sec:experimental_setting}. We fit mixed-effects logistic models \citep{breslow1993} grouped by question and language where the fixed effect is image latent similarity and the response variable is binary agreement of the final answer: $\texttt{agreement\_with\_english} \sim \texttt{image\_sim} + (1|\texttt{question}) + (1|\texttt{language})$. As a baseline, we also fit models where the predictor is the similarity between the mean-pooled latents of the textual question (preceding the image), though we note that these two similarities are closely intertwined. 

We report regression coefficients in \autoref{fig:interp}, which indicate the increase in log-odds per standard deviation of cosine similarity. We observe that both image and text latents are highly predictive of the downstream answer after reasoning. Furthermore, image and text latents are roughly equally predictive at intermediate layers, indicating that the image latents carry crucial language-specific variation---i.e., there are perception differences across languages. These results provide support for image latents as a crosslingual alignment target.

\section{Dataset \& Languages}
\label{sec:data_appendix}

\autoref{tab:languages} displays the languages used in our experiments. The list of languages was selected from languages our authors were familiar with or had worked with before, and we aimed for good coverage over the resource levels defined in \citet{joshi-etal-2020-state}. Languages (excluding sources) were split randomly into the training target and eval-only sets. 

As the datasets used in this work are written in English, we produced multilingual versions via a machine translation pipeline. Specifically, we use three different open-source models to generate a candidate translation for each question: \textbf{DeepSeek-V3.2}, \textbf{Mistral Large 2}, and \textbf{Qwen 3 235B} \citep{deepseekai2025deepseekv32pushingfrontieropen,MistralAI2026,yang2025qwen3technicalreport}. Then, we follow the \textbf{AutoMQM} evaluation method and use a fourth model, \textbf{Gemma 3 27B}, to identify and categorize errors, which we then convert to a numerical score \citep{fernandes-etal-2023-devil,gemmateam2025gemma3technicalreport}. We drop the candidate translation with the lowest score and then use the Gemma model to fuse the two remaining candidates, replicating the prompting strategy of \citet{vernikos-popescu-belis-2024-dont}. We report chrF++ scores for translation from English into each language in \autoref{tab:flores_chrf}, using 200 gold-labeled examples from the FLORES+ dataset \citep{nllb2024scaling}.

\begin{table*}[tbh!]
\small
    \centering
    \begin{tabular}{l|c c |c}
    \toprule
        Language & Resource Level & Bytes in FineWeb & Split \\
        \midrule
        English [en] & 5 & 113.3 TB & Training source  \\
        Mandarin Chinese [zh] & 5 & 2.7 TB & Training source \\
        Russian [ru] & 4 & 6.4 TB & Training source \\
        \midrule
        Amharic [am] & 2 & 2.7 GB & Training target \\
        Bengali [bn] & 3 & 93.5 GB & Eval-only \\
        Gujarati [gu] & 1 & 12.6 GB & Training target \\
        Hungarian [hu] & 4 & 214.4 GB  & Eval-only \\
        Nepali [ne] & 1 & 27.0 GB & Training target \\
        Paraguayan Guaraní [gn] & 1 & 41.6 MB & Training target \\
        Sanskrit [sa] & 2 & 350.8 MB & Eval-only \\
        Serbian [sr] & 4 & 28.8 GB & Eval-only \\
        Sindhi [sd] & 1 & 1.3 GB & Training target \\
        Swahili [sw] & 2 & 3.3 GB & Training target \\
        Tamil [ta] & 3 & 39.7 GB & Training target \\
        Thai [th] & 3 & 299.2 GB & Training target \\
        \bottomrule
    \end{tabular}
    \caption{Languages used in our experiments. Resource levels are from the scale defined by \citet{joshi-etal-2020-state}. Datasets in all languages are created via our machine translation pipeline. All of our methods involve training on prompts in the \textcolor{RedOrange}{\textbf{training target}} languages, using English, Chinese, and Russian as \textcolor{blue}{\textbf{training source}} languages, and additionally evaluating on the held-out \textcolor{Green}{\textbf{eval-only}} languages. This distribution was chosen randomly.}
    \label{tab:languages}
\end{table*}

\begin{table*}[tb!]
    \small
    \centering
    \begin{tabular}{l|c c c c c c c c c c c c c c | c}
    \toprule
         & am & bn & gn & gu & hu & ne & ru & sa & sd & sr & sw & ta & th & zh & Avg \\
         \midrule
         Pipeline & 30.4 & 44.2 & 26.2 & 47.8 & 54.4 & 46.9 & 57.1 & 25.7 & 40.6 & 37.5 & 59.2 & 50.1 & 45.9 & 28.2 & 42.4 \\
         \bottomrule
    \end{tabular}
    \caption{chrF++ of the translation pipeline on 200 FLORES+ devtest sentences, translated from English into each language.}
    \label{tab:flores_chrf}
\end{table*}

\section{Additional Experiments}

\subsection{Effect of Similarity Function}
\begin{figure}
    \centering
    \includegraphics[width=\linewidth]{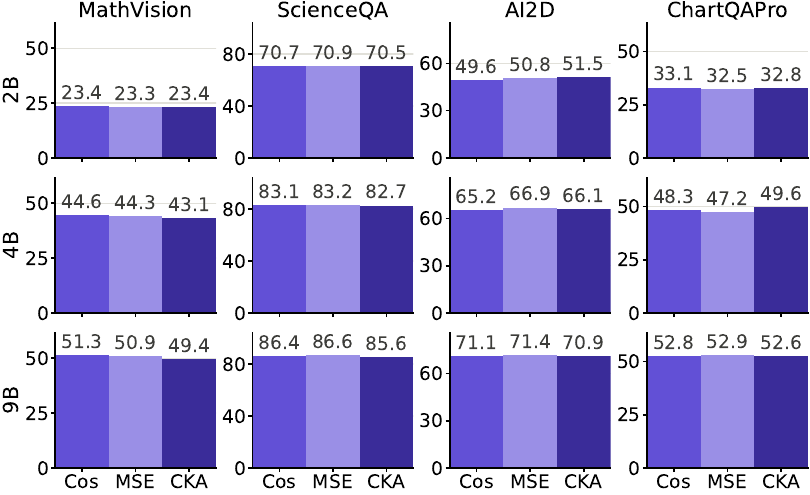}
    \caption{LIA results for \textcolor{RedOrange}{\textbf{training target languages}} with different distance/similarity functions at layer 15: cosine similarity, MSE, or CKA. All three tend to perform roughly the same.}
    \label{fig:lia_loss_abl}
\end{figure}

\autoref{fig:lia_loss_abl} reports average results for layer 15 with different similarity metrics. In addition to the cosine similarity loss, we compute a mean squared error (MSE), which is sensitive to differences in latent vector magnitude, and the centered kernel alignment (CKA) loss, which considers the relative structure of latents for each token in the batch and has been successful for distillation \citep{Saha_Bialkowski_Khalifa_2022,zhou2024rethinkingcenteredkernelalignment}. We find that LIA is very robust to the choice of similarity metric, with no clear winner.

\subsection{Crosslingual Disparities}
\label{sec:gemma_results}

We compare the magnitude of the crosslingual disparity for the Qwen 2B and Gemma E2B models, reporting the average performance for the set of source languages and target languages (\autoref{tab:gemma_qwen_base}). Gemma tends to have a smaller gap between source and targets, corroborating our findings in \autoref{fig:lia_lift_vs_spread} that the crosslingual gap correlates with gains from LIA.

\begin{table}[h!]
    \setlength{\tabcolsep}{3pt}
    \centering
    \small
    \begin{tabular}{l|c c|c c|c c|c c}
    \toprule
         & \multicolumn{2}{c|}{\textbf{Mat}} & \multicolumn{2}{c|}{\textbf{Sci}} & \multicolumn{2}{c|}{\textbf{AI2}} & \multicolumn{2}{c}{\textbf{Cha}} \\
         & Src & Tgt & Src & Tgt & Src & Tgt & Src & Tgt \\
         \midrule
         Qwen 2B & 31.5 & 19.1 & 80.7 & 60.2 & 70.9 & 41.0 & 48.9 & 24.8 \\
         Gem. E2B & 40.3 & 31.6 & 75.6 & 67.6 & 68.7 & 56.8 & 43.5 & 35.1 \\
         \bottomrule
    \end{tabular}
    \caption{Base model (Qwen 2B and Gemma) \textsc{Average}@4 scores with reasoning, averaged over the source (en, ru, zh) and training target languages. Gemma shows a smaller crosslingual disparity than Qwen 2B, explaining the reduced gains from LIA training in \autoref{tab:gemma_results}.}
    \label{tab:gemma_qwen_base}
\end{table}

\subsection{Effect of Training Latents}
As the goal is to force image latents to be similar regardless of language, a simpler intervention is to replace latents directly at test-time with the latents from a high-resource prompt. We run these experiments on the 2B Qwen model, copying latents from English, and report the results compared to the base model and LIA in \autoref{tab:hotswap_2b}. We observe that test-time replacement barely changes scores from the base model. 

\begin{table}[tb!]
    \small
    \centering
    \begin{tabular}{l|c c c c }
    \toprule
         & Mat & Sci & AI2 & Cha \\
         \midrule
         Base & 19.1 & 60.2 & 41.0 & 24.8 \\
         \midrule
         Test-time repl. & 19.2 & 60.6 & 42.7 & 25.1 \\
         LIA & \textbf{23.4} & \textbf{70.7} & \textbf{49.6} & \textbf{33.1} \\
         \bottomrule
    \end{tabular}
    \caption{\textsc{Average}@4 scores for Qwen 3.5 2B \textbf{with reasoning}, averaged over the eight \textcolor{RedOrange}{\textbf{training target languages}}, comparing LIA to a test-time intervention that replaces image latents with the English equivalents. }
    \label{tab:hotswap_2b}
\end{table}

\section{Full Results}
\label{sec:full_results_appendix}
We provide the full per-language results for the headline results of \autoref{sec:results} below in  
\autoref{tab:results_all_reasoning_mathvision}, \autoref{tab:results_all_reasoning_scienceqa}, \autoref{tab:results_all_reasoning_ai2d}, \autoref{tab:results_all_reasoning_chartqapro}, and \autoref{tab:results_all_noreasoning_mathvision}, \autoref{tab:results_all_noreasoning_scienceqa}, \autoref{tab:results_all_noreasoning_ai2d}, \autoref{tab:results_all_noreasoning_chartqapro}.

\input{tables/all_reasoning_mathvision}
\input{tables/all_reasoning_scienceqa}
\input{tables/all_reasoning_ai2d}
\input{tables/all_reasoning_chartqapro}
\input{tables/all_noreasoning_mathvision}
\input{tables/all_noreasoning_scienceqa}
\input{tables/all_noreasoning_ai2d}
\input{tables/all_noreasoning_chartqapro}

\end{document}

%% file: figures/method_figure_vertical.tex
\begin{figure}[!tb]
  \centering
  \resizebox{0.8\linewidth}{!}{%
    \begin{circuitikz}
      \tikzstyle{every node}=[font=\fontsize{18.2pt}{23.7pt}\selectfont]
      \draw [ color={rgb,255:red,255; green,0; blue,0}, draw opacity=1, line width=1.8pt, -{Stealth[scale=1.5]}, ] (0.2007,5.4243) .. controls (1.25,4.5) and (1.25,1) .. (0.25,0.125) ;
      \draw [ color={rgb,255:red,255; green,0; blue,0}, draw opacity=1, line width=1.8pt, -{Stealth[scale=1.5]}, ] (1.7007,5.4243) .. controls (2.75,4.5) and (2.75,1) .. (1.75,0.125) ;
      \draw [ color={rgb,255:red,255; green,0; blue,0}, draw opacity=1, line width=1.8pt, -{Stealth[scale=1.5]}, ] (3.2007,5.4243) .. controls (4.25,4.5) and (4.25,1) .. (3.25,0.125) ;
      \node (tikzmaker) [shift={(0.625, -0.625)}] at (-0.875,3) {\includegraphics[width=1.25cm]{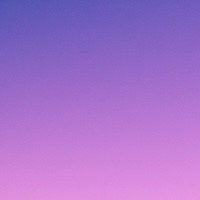}};
      \draw [ line width=1pt ] (-0.875,3) rectangle (0.375,1.75);
      \node[anchor=center, align=center] at (-0.25,2.375) {$t_1$};
      \node (tikzmaker) [shift={(0.625, -0.625)}] at (2.125,3) {\includegraphics[width=1.25cm]{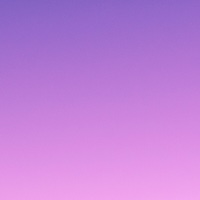}};
      \node (tikzmaker) [shift={(0.625, -0.625)}] at (0.625,3) {\includegraphics[width=1.25cm]{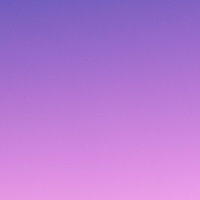}};
      \draw [ line width=1pt ] (-5.375,3) rectangle (-1.125,1.75);
      \node[anchor=center, align=center, font=\fontsize{9.1pt}{11.8pt}\selectfont] at (-3.25,2.375) {\textbf{What color is the sky?}};
      \draw [ line width=1pt ] (-0.25,4.125) circle (0.637cm) node {$z_1^{(1)}$} ;
      \draw [ fill={rgb,255:red,255; green,255; blue,255}, fill opacity=1, line width=1pt ] (1.25,4.125) circle (0.637cm) node {$z_2^{(1)}$} ;
      \draw [ line width=1pt ] (0.625,3) rectangle (1.875,1.75);
      \node[anchor=center, align=center] at (1.25,2.375) {$t_2$};
      \draw [ line width=1pt ] (2.125,3) rectangle (3.375,1.75);
      \node[anchor=center, align=center] at (2.75,2.375) {$t_3$};
      \draw [ fill={rgb,255:red,255; green,255; blue,255}, fill opacity=1, line width=1pt ] (2.75,4.125) circle (0.637cm) node {$z_3^{(1)}$} ;
      \draw [ color={rgb,255:red,0; green,14; blue,255}, draw opacity=1 , line width=1pt ] (-0.25,5.875) circle (0.637cm) node[ text opacity=1] {{\color[RGB]{22,0,255}$z_1^{(2)}$}} ;
      \draw [-{Stealth[scale=1.5]}, ] (-0.25,3) -- (-0.25,3.5);
      \draw [-{Stealth[scale=1.5]}, ] (1.25,3) -- (1.25,3.5);
      \draw [-{Stealth[scale=1.5]}, ] (2.75,3) -- (2.75,3.5);
      \draw [-{Stealth[scale=1.5]}, dashed] (-3.375,3.125) .. controls (-2.75,3.75) and (-2.625,4.125) .. (-1.375,4.125);
      \draw [-{Stealth[scale=1.5]}, dashed] (-3.375,3.125) .. controls (-3.375,5.375) and (-2.875,5.75) .. (-1.25,5.875);
      \draw [ color={rgb,255:red,0; green,14; blue,255}, draw opacity=1 , fill={rgb,255:red,255; green,255; blue,255}, fill opacity=1, line width=1pt ] (1.25,5.875) circle (0.637cm) node[ text opacity=1] {{\color[RGB]{22,0,255}$z_2^{(2)}$}} ;
      \draw [ color={rgb,255:red,0; green,14; blue,255}, draw opacity=1 , fill={rgb,255:red,255; green,255; blue,255}, fill opacity=1, line width=1pt ] (2.75,5.875) circle (0.637cm) node[ text opacity=1] {{\color[RGB]{22,0,255}$z_3^{(2)}$}} ;
      \draw [-{Stealth[scale=1.5]}, ] (2.75,4.75) -- (2.75,5.25);
      \draw [-{Stealth[scale=1.5]}, ] (1.25,4.75) -- (1.25,5.25);
      \draw [-{Stealth[scale=1.5]}, ] (-0.25,4.75) -- (-0.25,5.25);
      \node (tikzmaker) [shift={(0.625, -0.625)}] at (2.1249999999999933,-3.375) {\includegraphics[width=1.25cm]{figures/sky3}};
      \node (tikzmaker) [shift={(0.625, -0.625)}] at (0.6249999999999932,-3.375) {\includegraphics[width=1.25cm]{figures/sky2}};
      \node (tikzmaker) [shift={(0.625, -0.625)}] at (-0.8750000000000068,-3.375) {\includegraphics[width=1.25cm]{figures/sky1}};
      \draw [ line width=1pt ] (-5.375,-3.375) rectangle (-1.125,-4.625);
      \node[anchor=center, align=center, font=\fontsize{9.1pt}{11.8pt}\selectfont] at (-3.25,-4) {\textbf{¿De qué color es el cielo?}};
      \draw [ line width=1pt ] (-0.875,-3.375) rectangle (0.375,-4.625);
      \node[anchor=center, align=center] at (-0.25,-4) {$t_1$};
      \draw [ line width=1pt ] (-0.25,-2.25) circle (0.637cm) node {$z'^{(1)}_1$} ;
      \draw [ line width=1pt ] (1.25,-2.25) circle (0.637cm) node {$z'^{(1)}_2$} ;
      \draw [ line width=1pt ] (0.625,-3.375) rectangle (1.875,-4.625);
      \node[anchor=center, align=center] at (1.25,-4) {$t_2$};
      \draw [ line width=1pt ] (2.125,-3.375) rectangle (3.375,-4.625);
      \node[anchor=center, align=center] at (2.75,-4) {$t_3$};
      \draw [ line width=1pt ] (2.75,-2.25) circle (0.637cm) node {$z'^{(1)}_3$} ;
      \draw [ color={rgb,255:red,255; green,0; blue,0}, draw opacity=1 , line width=1pt ] (-0.25,-0.5) circle (0.637cm) node[ text opacity=1] {{\color[RGB]{255,0,0}$z'^{(2)}_1$}} ;
      \draw [-{Stealth[scale=1.5]}, ] (-0.25,-3.375) -- (-0.25,-2.875);
      \draw [-{Stealth[scale=1.5]}, ] (1.25,-3.375) -- (1.25,-2.875);
      \draw [-{Stealth[scale=1.5]}, ] (2.75,-3.375) -- (2.75,-2.875);
      \draw [-{Stealth[scale=1.5]}, dashed] (-3.375,-3.25) .. controls (-2.75,-2.625) and (-2.625,-2.25) .. (-1.375,-2.25);
      \draw [-{Stealth[scale=1.5]}, dashed] (-3.375,-3.25) .. controls (-3.25,-0.875) and (-2.875,-0.625) .. (-1.25,-0.5);
      \draw [ color={rgb,255:red,255; green,0; blue,0}, draw opacity=1 , fill={rgb,255:red,255; green,255; blue,255}, fill opacity=1, line width=1pt ] (1.25,-0.5) circle (0.637cm) node[ text opacity=1] {{\color[RGB]{255,0,0}$z'^{(2)}_2$}} ;
      \draw [ color={rgb,255:red,255; green,0; blue,0}, draw opacity=1 , fill={rgb,255:red,255; green,255; blue,255}, fill opacity=1, line width=1pt ] (2.75,-0.5) circle (0.637cm) node[ text opacity=1] {{\color[RGB]{255,0,0}$z'^{(2)}_3$}} ;
      \draw [-{Stealth[scale=1.5]}, ] (2.75,-1.625) -- (2.75,-1.125);
      \draw [-{Stealth[scale=1.5]}, ] (1.25,-1.625) -- (1.25,-1.125);
      \draw [-{Stealth[scale=1.5]}, ] (-0.25,-1.625) -- (-0.25,-1.125);
      \node [font=\fontsize{10.95pt}{14.2pt}\selectfont, color={rgb,255:red,255; green,0; blue,0}, text opacity=1, ] at (-0.375,0.875) {\textbf{cos(z,z')}};
      \node (tikzmaker) [shift={(-0.625, --0.4375)}] at (1.8749999999999931,-6) {\includegraphics[width=1.25cm]{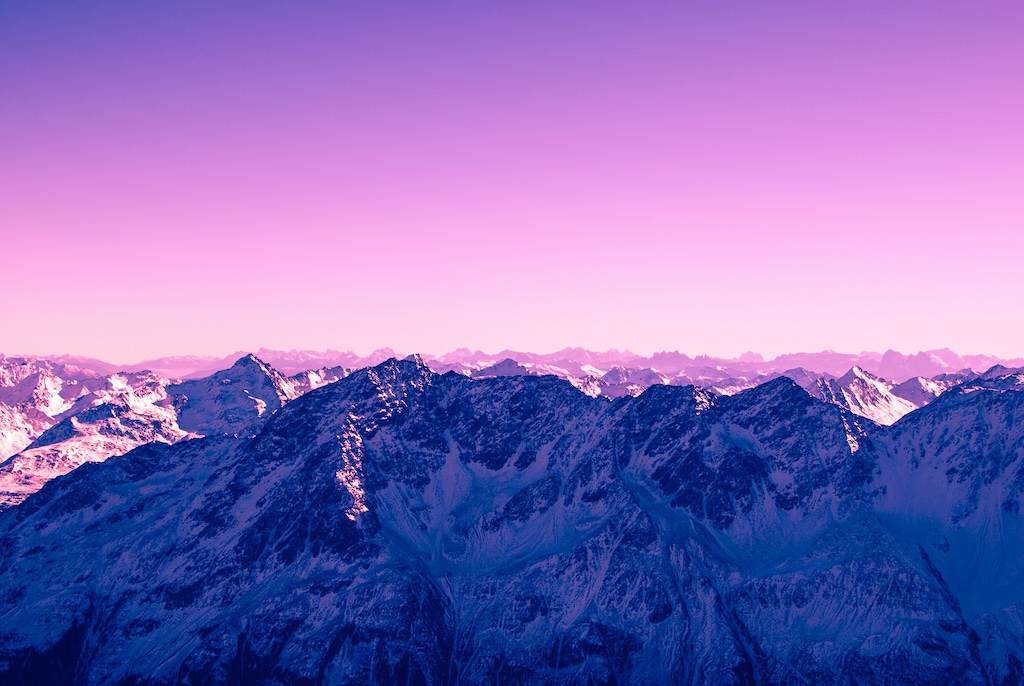}};
      \draw [dashed] (0.625,-5.125) -- (-0.875,-4.625);
      \draw [dashed] (1.875,-5.125) -- (3.375,-4.625);
    \end{circuitikz}
  }%
\caption{An overview of the LIA method. We train the model so that image latents for prompts in a lower-resource target language (here Spanish) match those in a higher-resource source language (English). We select latents at some intermediate layer; here, layer 2.}
\label{fig:method}
\end{figure}

%% file: tables/target_reasoning.tex
\begin{table*}[tb!]
    \small
    \centering
    \begin{tabular}{l|c c c c | c c c c | c c c c }
    \toprule
         & \multicolumn{4}{|c|}{Qwen 2b} & \multicolumn{4}{|c|}{Qwen 4b} & \multicolumn{4}{|c}{Qwen 9b} \\
         & Mat & Sci & AI2 & Cha & Mat & Sci & AI2 & Cha & Mat & Sci & AI2 & Cha \\
         \midrule
         Base & 19.1 & 60.2 & 41.0 & 24.8 & 40.4 & 76.6 & 59.5 & 43.3 & 49.8 & 81.8 & 66.6 & 45.5 \\
         \midrule
         Translate-Test & 19.3 & 59.8 & 38.5 & 31.3 & 38.0 & 75.3 & 52.3 & 41.4 & 46.6 & 79.6 & 59.6 & 46.8 \\
         SDRRL & 19.5 & 60.2 & 43.5 & 31.4 & 40.6 & 81.6 & 64.5 & \textbf{48.9} & 50.9 & 84.7 & 70.9 & \textbf{54.4} \\
         SDRRL+CoT & 22.6 & 65.7 & 43.5 & 32.0 & 39.3 & 79.8 & 59.3 & 46.2 & 44.2 & 83.1 & 65.2 & 51.4 \\
         Prompt Align & 18.0 & 62.0 & 41.9 & 24.9 & 39.2 & 79.7 & 59.6 & 42.6 & 46.1 & 84.2 & 66.8 & 49.4 \\
         LIA & \textbf{23.4} & \textbf{70.7} & \textbf{49.6} & \textbf{33.1} & \textbf{44.6} & \textbf{83.1} & \textbf{65.2} & 48.3 & \textbf{51.3} & \textbf{86.4} & \textbf{71.1} & 52.8 \\
         \bottomrule
    \end{tabular}
    \caption{\textsc{Average}@4 scores for each dataset and model \textbf{with reasoning}, averaged over the eight \textcolor{RedOrange}{\textbf{training target languages}}. \textbf{Mat} $=$ MATH-Vision, \textbf{Sci} $=$ ScienceQA, \textbf{AI2} $=$ AI2D, \textbf{Cha} $=$ ChartQAPro.}
    \label{tab:results_targets_reasoning}
\end{table*}

%% file: tables/heldout_reasoning.tex
\begin{table*}[tb!]
    \small
    \centering
    \begin{tabular}{l|c c c c | c c c c | c c c c }
    \toprule
         & \multicolumn{4}{|c|}{Qwen 2b} & \multicolumn{4}{|c|}{Qwen 4b} & \multicolumn{4}{|c}{Qwen 9b} \\
         & Mat & Sci & AI2 & Cha & Mat & Sci & AI2 & Cha & Mat & Sci & AI2 & Cha \\
         \midrule
         Base & 22.6 & 67.1 & 50.1 & 34.3 & 43.9 & 80.4 & 68.5 & 50.2 & 53.1 & 86.8 & 77.1 & 53.4 \\
         \midrule
         Translate-Test & 24.5 & 67.2 & 48.0 & \textbf{37.7} & 46.0 & 82.9 & 68.1 & 48.8 & 52.8 & 85.7 & 74.7 & 53.8 \\
         SDRRL & 23.0 & 63.4 & 49.3 & 36.2 & 44.8 & 84.4 & \textbf{75.0} & \textbf{54.1} & \textbf{54.6} & 88.5 & \textbf{80.5} & \textbf{59.0} \\
         SDRRL+CoT & \textbf{26.7} & 70.6 & 51.9 & 37.2 & 44.0 & 83.7 & 71.8 & 51.7 & 48.6 & 86.7 & 76.8 & 56.5 \\
         Prompt Align & 19.9 & 64.8 & 45.6 & 27.2 & 42.2 & 82.3 & 68.0 & 46.5 & 48.8 & 86.7 & 73.1 & 52.8 \\
         LIA & 25.9 & \textbf{73.2} & \textbf{55.4} & 36.7 & \textbf{47.1} & \textbf{86.0} & 73.4 & 50.2 & 53.1 & \textbf{88.6} & 77.8 & 54.7 \\
         \bottomrule
    \end{tabular}
    \caption{\textsc{Average}@4 scores for each dataset and model \textbf{with reasoning}, averaged over the four held-out \textcolor{Green}{\textbf{eval-only languages}}. \textbf{Mat} $=$ MATH-Vision, \textbf{Sci} $=$ ScienceQA, \textbf{AI2} $=$ AI2D, \textbf{Cha} $=$ ChartQAPro.}
    \label{tab:results_heldout_reasoning}
\end{table*}

%% file: tables/gemma_reasoning.tex
\begin{table}[tb!]
    \small
    \centering
    \begin{tabular}{l|c c c c}
    \toprule
         & Mat & Sci & AI2 & Cha \\
         \midrule
         Base & 31.6 & 67.6 & 56.8 & 35.1 \\
         \midrule
         SDRRL & 23.3 & 35.7 & 26.2 & 21.7 \\
         LIA & \textbf{32.6} & \textbf{70.7} & \textbf{57.3} & \textbf{37.8} \\
         \bottomrule
    \end{tabular}
    \caption{\textsc{Average}@4 scores for Gemma 4 E2B with reasoning, averaged over the training target languages.}
    \label{tab:gemma_results}
\end{table}

%% file: tables/target_noreasoning.tex
\begin{table*}[tb!]
    \small
    \centering
    \begin{tabular}{l|c c c c | c c c c | c c c c }
    \toprule
         & \multicolumn{4}{|c|}{Qwen 2b} & \multicolumn{4}{|c|}{Qwen 4b} & \multicolumn{4}{|c}{Qwen 9b} \\
         & Mat & Sci & AI2 & Cha & Mat & Sci & AI2 & Cha & Mat & Sci & AI2 & Cha \\
         \midrule
         Base & 10.5 & 37.6 & 27.5 & 12.8 & 11.1 & 48.2 & 36.4 & 25.3 & 12.6 & 57.0 & 42.1 & 25.1 \\
         \midrule
         Translate-Test & 10.9 & 42.6 & 30.8 & \textbf{22.0} & 11.9 & 57.4 & 39.3 & 27.9 & 13.1 & 65.0 & 48.0 & 33.1 \\
         SDRRL & \textbf{13.7} & \textbf{47.4} & \textbf{37.3} & 20.1 & \textbf{16.3} & \textbf{61.4} & \textbf{50.1} & \textbf{29.9} & \textbf{19.4} & \textbf{69.7} & \textbf{56.8} & \textbf{35.3} \\
         SDRRL+CoT & 11.7 & 40.2 & 30.1 & 18.9 & 10.9 & 50.0 & 38.4 & 27.2 & 12.1 & 59.1 & 44.9 & 32.2 \\
         Prompt Align & 10.0 & 38.4 & 27.3 & 14.7 & 11.3 & 49.5 & 39.7 & 25.4 & 10.9 & 60.6 & 48.2 & 28.8 \\
         LIA & 11.5 & 43.4 & 32.9 & 19.7 & 12.6 & 56.8 & 44.9 & 27.3 & 13.4 & 66.0 & 53.4 & 33.7 \\
         \bottomrule
    \end{tabular}
    \caption{\textsc{Average}@4 scores for each dataset and model \textbf{without reasoning}, averaged over the eight \textcolor{RedOrange}{\textbf{training target languages}}. \textbf{Mat} $=$ MATH-Vision, \textbf{Sci} $=$ ScienceQA, \textbf{AI2} $=$ AI2D, \textbf{Cha} $=$ ChartQAPro.}
    \label{tab:results_targets_noreasoning}
\end{table*}

%% file: tables/lia_src_lang_ablation.tex
\begin{table}[tb!]
    \small
    \centering
    \begin{tabular}{l|c c c }
    \toprule
         Sources & Qwen 2b & Qwen 4b & Qwen 9b \\
         \midrule
         Base & 36.3 & 55.0 & 60.9 \\
         \midrule
         en+zh+ru & \textbf{44.2} & 60.3 & \textbf{65.4} \\
         en+zh & 43.6 & \textbf{60.5} & 65.2 \\
         en & 42.6 & 59.8 & 64.6 \\
         bn+hu+sa & 32.3 & 56.0 & 61.5 \\
         \bottomrule
    \end{tabular}
    \caption{LIA with different source languages: \textsc{Average}@4 \textbf{with reasoning}, averaged over the eight \textcolor{RedOrange}{\textbf{training target languages}} and the four datasets.}
    \label{tab:lia_src_lang_ablation}
\end{table}

%% file: tables/flipped_ablation.tex
\begin{table}[tb!]
    \small
    \centering
    \begin{tabular}{l|c c c }
    \toprule
         & Qwen 2b & Qwen 4b & Qwen 9b \\
         \midrule
         Base & 36.3 & 55.0 & 60.9 \\
         \midrule
         Base (flipped) & 38.1 & 56.8 & 62.7 \\
         LIA (flipped) & \textbf{46.6} & \textbf{62.5} & \textbf{66.9} \\
         \bottomrule
    \end{tabular}
    \caption{Placing the image before the text (flipped): \textsc{Average}@4 \textbf{with reasoning}, averaged over the eight \textcolor{RedOrange}{\textbf{training target languages}} and the four datasets.}
    \label{tab:flipped_ablation}
\end{table}

%% file: tables/all_reasoning_mathvision.tex
\begin{table*}[tb!]
    \setlength{\tabcolsep}{3pt}
    \centering
    \resizebox{\textwidth}{!}{
    \begin{tabular}{l|c c c c | c c c c c c c c c | c c c c c }
    \toprule
         & \multicolumn{4}{|c|}{\textbf{Source}} & \multicolumn{9}{|c|}{\textbf{Target}} & \multicolumn{5}{|c}{\textbf{Eval-only}} \\
         & en & ru & zh & Avg & am & gn & gu & ne & sd & sw & ta & th & Avg & bn & hu & sa & sr & Avg \\
         \midrule
         \multicolumn{19}{l}{\textit{Qwen 3.5 2B}} \\
         \midrule
         Base & \textbf{33.2} & 31.2 & 30.1 & 31.5{\scriptsize $\pm$0.6} & 20.6 & 12.7 & 22.6 & 18.8 & 22.5 & 22.9 & 14.6 & 18.2 & 19.1{\scriptsize $\pm$0.3} & 21.4 & 22.6 & 16.0 & 30.4 & 22.6{\scriptsize $\pm$0.9} \\
         \midrule
         Translate-Test & - & 32.4 & 31.0 & - & 20.6 & 15.9 & 20.9 & 17.6 & 23.0 & 21.2 & 15.5 & 19.9 & 19.3{\scriptsize $\pm$0.2} & 21.6 & \textbf{29.0} & 16.8 & 30.4 & 24.5{\scriptsize $\pm$0.8} \\
         SDRRL & 26.5 & 27.3 & 25.9 & 26.5{\scriptsize $\pm$0.2} & 19.5 & 16.4 & 21.7 & 20.1 & 21.3 & 19.3 & 18.5 & 19.4 & 19.5{\scriptsize $\pm$0.4} & 21.3 & 25.3 & 19.7 & 25.8 & 23.0{\scriptsize $\pm$0.4} \\
         SDRRL+CoT & 32.2 & \textbf{32.5} & \textbf{31.2} & \textbf{31.9}{\scriptsize $\pm$0.7} & 22.0 & 18.5 & 25.3 & 23.7 & 24.2 & 24.5 & 19.4 & 23.4 & 22.6{\scriptsize $\pm$0.5} & \textbf{25.1} & 28.3 & \textbf{22.6} & \textbf{30.9} & \textbf{26.7}{\scriptsize $\pm$0.5} \\
         Prompt Align & 24.8 & 25.0 & 24.7 & 24.8{\scriptsize $\pm$0.7} & 16.6 & 15.2 & 18.8 & 19.0 & 18.5 & 18.5 & 17.6 & 19.6 & 18.0{\scriptsize $\pm$0.5} & 18.6 & 21.5 & 16.6 & 22.7 & 19.9{\scriptsize $\pm$1.4} \\
         LIA & 29.9 & 29.2 & 28.9 & 29.3{\scriptsize $\pm$0.6} & \textbf{22.7} & \textbf{18.9} & \textbf{25.7} & \textbf{24.8} & \textbf{24.5} & \textbf{25.1} & \textbf{21.6} & \textbf{24.3} & \textbf{23.4}{\scriptsize $\pm$0.6} & 24.4 & 28.2 & 21.1 & 30.1 & 25.9{\scriptsize $\pm$0.4} \\
         \midrule
         \multicolumn{19}{l}{\textit{Qwen 3.5 4B}} \\
         \midrule
         Base & 52.1 & 53.8 & 52.8 & \textbf{52.9}{\scriptsize $\pm$0.5} & \textbf{46.3} & 19.7 & 43.3 & 45.4 & \textbf{46.9} & 45.0 & 30.0 & 47.0 & 40.4{\scriptsize $\pm$0.5} & \textbf{46.4} & 45.1 & 30.7 & \textbf{53.2} & 43.9{\scriptsize $\pm$0.6} \\
         \midrule
         Translate-Test & - & \textbf{54.2} & 52.4 & - & 43.8 & 24.0 & 43.1 & 39.1 & 44.3 & 43.9 & 25.1 & 40.5 & 38.0{\scriptsize $\pm$0.3} & 44.0 & \textbf{52.7} & 34.5 & 53.0 & 46.0{\scriptsize $\pm$0.3} \\
         SDRRL & 47.0 & 49.3 & 48.2 & 48.2{\scriptsize $\pm$0.7} & 43.0 & 27.9 & 46.0 & 43.9 & 42.0 & 42.8 & 35.8 & 43.2 & 40.6{\scriptsize $\pm$0.8} & 42.4 & 48.5 & 39.4 & 49.1 & 44.8{\scriptsize $\pm$0.9} \\
         SDRRL+CoT & 50.3 & 50.0 & 49.6 & 50.0{\scriptsize $\pm$0.7} & 41.1 & 26.9 & 43.4 & 42.9 & 41.3 & 41.5 & 34.3 & 43.2 & 39.3{\scriptsize $\pm$0.2} & 41.5 & 48.1 & 37.9 & 48.5 & 44.0{\scriptsize $\pm$0.6} \\
         Prompt Align & 48.8 & 47.0 & 49.1 & 48.3{\scriptsize $\pm$0.7} & 38.1 & 25.4 & 42.5 & 44.1 & 40.6 & 41.3 & 38.9 & 42.9 & 39.2{\scriptsize $\pm$0.8} & 39.7 & 47.1 & 35.2 & 47.0 & 42.2{\scriptsize $\pm$0.5} \\
         LIA & \textbf{52.2} & 53.1 & \textbf{53.4} & \textbf{52.9}{\scriptsize $\pm$0.8} & 44.9 & \textbf{30.5} & \textbf{49.9} & \textbf{47.1} & 45.9 & \textbf{47.0} & \textbf{42.8} & \textbf{48.3} & \textbf{44.6}{\scriptsize $\pm$0.8} & 45.7 & 50.4 & \textbf{40.0} & 52.4 & \textbf{47.1}{\scriptsize $\pm$0.2} \\
         \midrule
         \multicolumn{19}{l}{\textit{Qwen 3.5 9B}} \\
         \midrule
         Base & 58.1 & 59.9 & \textbf{60.2} & \textbf{59.4}{\scriptsize $\pm$0.4} & \textbf{55.3} & 24.5 & 54.9 & 53.4 & \textbf{55.0} & \textbf{56.1} & 44.5 & 54.5 & 49.8{\scriptsize $\pm$0.5} & \textbf{54.7} & 53.3 & 45.6 & \textbf{59.0} & 53.1{\scriptsize $\pm$0.3} \\
         \midrule
         Translate-Test & - & 58.8 & 58.7 & - & 51.3 & 28.2 & 52.7 & 48.9 & 53.2 & 53.9 & 34.3 & 50.0 & 46.6{\scriptsize $\pm$0.3} & 49.9 & \textbf{57.9} & 45.0 & 58.4 & 52.8{\scriptsize $\pm$0.6} \\
         SDRRL & \textbf{59.1} & \textbf{60.2} & 58.8 & \textbf{59.4}{\scriptsize $\pm$0.9} & 53.1 & 34.2 & \textbf{56.6} & 54.2 & 52.7 & 53.4 & 48.8 & 54.5 & 50.9{\scriptsize $\pm$0.1} & 52.7 & \textbf{57.9} & \textbf{49.3} & 58.6 & \textbf{54.6}{\scriptsize $\pm$0.7} \\
         SDRRL+CoT & 51.5 & 52.2 & 48.9 & 50.9{\scriptsize $\pm$0.3} & 47.5 & 28.7 & 48.5 & 47.9 & 46.7 & 47.2 & 39.9 & 47.0 & 44.2{\scriptsize $\pm$0.3} & 46.5 & 53.4 & 43.0 & 51.3 & 48.6{\scriptsize $\pm$0.6} \\
         Prompt Align & 55.5 & 54.4 & 55.5 & 55.1{\scriptsize $\pm$0.5} & 46.4 & 28.5 & 50.1 & 48.8 & 47.9 & 48.2 & 47.8 & 51.2 & 46.1{\scriptsize $\pm$0.6} & 46.5 & 54.2 & 40.4 & 54.0 & 48.8{\scriptsize $\pm$1.0} \\
         LIA & 58.6 & 58.3 & 58.4 & 58.4{\scriptsize $\pm$0.9} & 53.4 & \textbf{35.4} & 54.6 & \textbf{55.4} & 51.0 & 53.7 & \textbf{51.1} & \textbf{55.6} & \textbf{51.3}{\scriptsize $\pm$0.4} & 51.9 & 56.7 & 46.5 & 57.5 & 53.1{\scriptsize $\pm$0.4} \\
         \bottomrule
    \end{tabular}
    }
    \caption{Per-language \textsc{Average}@4 scores on \textbf{MATH-Vision} for each model \textbf{with reasoning}, with averages over the source, training target, and eval-only languages, $\pm$ the standard deviation over the four samples per question.}
    \label{tab:results_all_reasoning_mathvision}
\end{table*}

%% file: tables/all_reasoning_scienceqa.tex
\begin{table*}[tb!]
    \setlength{\tabcolsep}{3pt}
    \centering
    \resizebox{\textwidth}{!}{
    \begin{tabular}{l|c c c c | c c c c c c c c c | c c c c c }
    \toprule
         & \multicolumn{4}{|c|}{\textbf{Source}} & \multicolumn{9}{|c|}{\textbf{Target}} & \multicolumn{5}{|c}{\textbf{Eval-only}} \\
         & en & ru & zh & Avg & am & gn & gu & ne & sd & sw & ta & th & Avg & bn & hu & sa & sr & Avg \\
         \midrule
         \multicolumn{19}{l}{\textit{Qwen 3.5 2B}} \\
         \midrule
         Base & 83.6 & 80.3 & 78.3 & \textbf{80.7}{\scriptsize $\pm$0.8} & 58.8 & 36.8 & 68.9 & 60.7 & 68.3 & 70.2 & 52.7 & 64.9 & 60.2{\scriptsize $\pm$0.3} & 66.2 & 73.8 & 51.0 & 77.6 & 67.1{\scriptsize $\pm$0.6} \\
         \midrule
         Translate-Test & - & \textbf{81.2} & \textbf{80.8} & - & 52.6 & 52.1 & 67.7 & 61.3 & 65.8 & 68.8 & 48.1 & 62.3 & 59.8{\scriptsize $\pm$0.3} & 65.9 & \textbf{78.6} & 47.0 & 77.5 & 67.2{\scriptsize $\pm$0.6} \\
         SDRRL & 77.4 & 70.7 & 72.3 & 73.5{\scriptsize $\pm$0.2} & 51.2 & 56.6 & 64.0 & 63.6 & 62.0 & 63.1 & 56.7 & 64.8 & 60.2{\scriptsize $\pm$0.4} & 60.7 & 67.1 & 59.0 & 66.8 & 63.4{\scriptsize $\pm$0.5} \\
         SDRRL+CoT & 84.0 & 79.5 & 78.8 & \textbf{80.7}{\scriptsize $\pm$0.6} & 58.3 & 59.5 & 70.8 & 67.8 & 67.9 & 70.2 & 62.3 & 69.0 & 65.7{\scriptsize $\pm$0.5} & 65.9 & 76.3 & 63.4 & 76.9 & 70.6{\scriptsize $\pm$0.3} \\
         Prompt Align & 77.8 & 69.8 & 70.6 & 72.7{\scriptsize $\pm$0.6} & 52.8 & 61.5 & 65.2 & 64.0 & 63.2 & 65.0 & 60.3 & 64.2 & 62.0{\scriptsize $\pm$0.2} & 62.7 & 67.9 & 59.1 & 69.7 & 64.8{\scriptsize $\pm$0.6} \\
         LIA & \textbf{84.1} & 79.2 & 76.7 & 80.0{\scriptsize $\pm$0.6} & \textbf{61.6} & \textbf{64.7} & \textbf{75.5} & \textbf{73.2} & \textbf{74.1} & \textbf{73.5} & \textbf{69.4} & \textbf{73.4} & \textbf{70.7}{\scriptsize $\pm$0.6} & \textbf{69.9} & 78.5 & \textbf{65.7} & \textbf{78.8} & \textbf{73.2}{\scriptsize $\pm$0.3} \\
         \midrule
         \multicolumn{19}{l}{\textit{Qwen 3.5 4B}} \\
         \midrule
         Base & \textbf{91.3} & 88.6 & 88.8 & 89.6{\scriptsize $\pm$0.1} & 79.5 & 45.7 & 83.9 & 81.4 & 82.2 & 81.2 & 76.3 & 82.8 & 76.6{\scriptsize $\pm$0.1} & 83.3 & 88.0 & 63.1 & 87.1 & 80.4{\scriptsize $\pm$0.2} \\
         \midrule
         Translate-Test & - & \textbf{89.5} & 88.4 & - & 75.4 & 62.5 & 82.3 & 78.1 & 77.3 & 81.5 & 66.2 & 79.6 & 75.3{\scriptsize $\pm$0.4} & 83.2 & \textbf{89.5} & 71.2 & \textbf{87.8} & 82.9{\scriptsize $\pm$0.2} \\
         SDRRL & 89.3 & 87.8 & 88.1 & 88.4{\scriptsize $\pm$0.3} & \textbf{81.6} & 70.7 & 85.5 & 84.8 & 83.0 & 83.3 & 78.8 & 85.1 & 81.6{\scriptsize $\pm$0.4} & 84.3 & 87.2 & 79.8 & 86.1 & 84.4{\scriptsize $\pm$0.2} \\
         SDRRL+CoT & 90.9 & 88.0 & 88.8 & 89.2{\scriptsize $\pm$0.6} & 79.0 & 68.7 & 86.1 & 82.8 & 81.5 & 81.2 & 76.5 & 82.9 & 79.8{\scriptsize $\pm$0.2} & 84.1 & 87.6 & 76.6 & 86.6 & 83.7{\scriptsize $\pm$1.0} \\
         Prompt Align & 88.9 & 88.4 & 88.7 & 88.7{\scriptsize $\pm$0.4} & 78.6 & 71.9 & 83.0 & 82.4 & 80.9 & 80.3 & 77.6 & 82.8 & 79.7{\scriptsize $\pm$0.3} & 80.8 & 85.2 & 77.1 & 85.9 & 82.3{\scriptsize $\pm$0.3} \\
         LIA & 90.7 & 89.3 & \textbf{89.4} & \textbf{89.8}{\scriptsize $\pm$0.3} & 81.5 & \textbf{73.1} & \textbf{87.5} & \textbf{87.3} & \textbf{84.1} & \textbf{83.9} & \textbf{81.1} & \textbf{86.1} & \textbf{83.1}{\scriptsize $\pm$0.5} & \textbf{85.6} & 88.8 & \textbf{82.4} & 87.3 & \textbf{86.0}{\scriptsize $\pm$0.4} \\
         \midrule
         \multicolumn{19}{l}{\textit{Qwen 3.5 9B}} \\
         \midrule
         Base & \textbf{92.3} & 90.8 & \textbf{90.9} & 91.3{\scriptsize $\pm$0.4} & 83.1 & 61.2 & 87.0 & 84.2 & 85.7 & 86.5 & 82.1 & 85.0 & 81.8{\scriptsize $\pm$0.3} & 87.8 & 88.9 & 80.5 & 90.2 & 86.8{\scriptsize $\pm$0.7} \\
         \midrule
         Translate-Test & - & \textbf{91.4} & 90.8 & - & 80.9 & 63.3 & 86.1 & 83.0 & 84.6 & 84.8 & 69.3 & 85.1 & 79.6{\scriptsize $\pm$0.4} & 85.0 & \textbf{91.6} & 75.8 & \textbf{90.5} & 85.7{\scriptsize $\pm$0.2} \\
         SDRRL & 91.3 & 90.1 & 90.2 & 90.5{\scriptsize $\pm$0.1} & \textbf{85.5} & 73.4 & 87.9 & 87.6 & 86.2 & 87.0 & 83.5 & 86.7 & 84.7{\scriptsize $\pm$0.3} & 88.0 & 90.6 & \textbf{84.8} & \textbf{90.5} & 88.5{\scriptsize $\pm$0.7} \\
         SDRRL+CoT & 90.9 & 90.4 & 89.5 & 90.3{\scriptsize $\pm$0.3} & 82.0 & 71.0 & 87.8 & 86.2 & 85.7 & 85.5 & 80.6 & 85.9 & 83.1{\scriptsize $\pm$0.2} & 85.8 & 89.5 & 81.9 & 89.5 & 86.7{\scriptsize $\pm$0.5} \\
         Prompt Align & 90.7 & 90.7 & 90.1 & 90.5{\scriptsize $\pm$0.5} & 83.4 & 74.0 & 87.7 & 87.2 & 85.5 & 84.1 & 83.6 & 87.9 & 84.2{\scriptsize $\pm$0.3} & 85.2 & 88.9 & 82.8 & 89.9 & 86.7{\scriptsize $\pm$0.3} \\
         LIA & 92.2 & 91.2 & 90.7 & \textbf{91.4}{\scriptsize $\pm$0.4} & \textbf{85.5} & \textbf{75.5} & \textbf{89.8} & \textbf{89.0} & \textbf{87.9} & \textbf{88.6} & \textbf{86.3} & \textbf{88.4} & \textbf{86.4}{\scriptsize $\pm$0.1} & \textbf{88.3} & \textbf{91.6} & 83.9 & \textbf{90.5} & \textbf{88.6}{\scriptsize $\pm$0.3} \\
         \bottomrule
    \end{tabular}
    }
    \caption{Per-language \textsc{Average}@4 scores on \textbf{ScienceQA} for each model \textbf{with reasoning}, with averages over the source, training target, and eval-only languages, $\pm$ the standard deviation over the four samples per question.}
    \label{tab:results_all_reasoning_scienceqa}
\end{table*}

%% file: tables/all_reasoning_ai2d.tex
\begin{table*}[tb!]
    \setlength{\tabcolsep}{3pt}
    \centering
    \resizebox{\textwidth}{!}{
    \begin{tabular}{l|c c c c | c c c c c c c c c | c c c c c }
    \toprule
         & \multicolumn{4}{|c|}{\textbf{Source}} & \multicolumn{9}{|c|}{\textbf{Target}} & \multicolumn{5}{|c}{\textbf{Eval-only}} \\
         & en & ru & zh & Avg & am & gn & gu & ne & sd & sw & ta & th & Avg & bn & hu & sa & sr & Avg \\
         \midrule
         \multicolumn{19}{l}{\textit{Qwen 3.5 2B}} \\
         \midrule
         Base & 74.1 & 68.7 & 69.8 & 70.9{\scriptsize $\pm$0.5} & 37.9 & 24.6 & 49.5 & 43.4 & 49.3 & 44.3 & 29.9 & 49.2 & 41.0{\scriptsize $\pm$0.4} & 50.3 & 55.2 & 32.3 & \textbf{62.7} & 50.1{\scriptsize $\pm$1.1} \\
         \midrule
         Translate-Test & - & 65.8 & \textbf{71.9} & - & 34.1 & 31.1 & 43.2 & 37.6 & 45.4 & 41.7 & 29.8 & 45.1 & 38.5{\scriptsize $\pm$0.7} & 40.6 & 55.5 & 34.9 & 60.8 & 48.0{\scriptsize $\pm$0.3} \\
         SDRRL & 63.3 & 61.0 & 62.2 & 62.2{\scriptsize $\pm$0.7} & 37.8 & 32.4 & 49.9 & 49.0 & 45.5 & 44.9 & 38.1 & 50.6 & 43.5{\scriptsize $\pm$0.6} & 47.1 & 52.8 & 43.2 & 54.0 & 49.3{\scriptsize $\pm$0.8} \\
         SDRRL+CoT & \textbf{75.4} & 67.9 & 70.4 & 71.2{\scriptsize $\pm$1.3} & 37.7 & 32.7 & 50.8 & 48.9 & 46.9 & 43.9 & 38.1 & 48.7 & 43.5{\scriptsize $\pm$0.5} & 47.9 & 57.4 & 42.7 & 59.4 & 51.9{\scriptsize $\pm$1.2} \\
         Prompt Align & 62.5 & 55.5 & 61.7 & 59.9{\scriptsize $\pm$0.7} & 37.2 & 32.7 & 46.4 & 46.6 & 42.5 & 41.1 & 40.5 & 48.2 & 41.9{\scriptsize $\pm$0.3} & 41.6 & 47.2 & 41.6 & 51.9 & 45.6{\scriptsize $\pm$0.9} \\
         LIA & 74.2 & \textbf{69.9} & 70.1 & \textbf{71.4}{\scriptsize $\pm$0.9} & \textbf{41.9} & \textbf{37.4} & \textbf{57.6} & \textbf{54.1} & \textbf{52.3} & \textbf{50.6} & \textbf{45.1} & \textbf{57.9} & \textbf{49.6}{\scriptsize $\pm$0.6} & \textbf{50.6} & \textbf{60.5} & \textbf{48.3} & 62.4 & \textbf{55.4}{\scriptsize $\pm$0.6} \\
         \midrule
         \multicolumn{19}{l}{\textit{Qwen 3.5 4B}} \\
         \midrule
         Base & \textbf{83.5} & \textbf{81.6} & 80.3 & \textbf{81.8}{\scriptsize $\pm$0.4} & 58.4 & 27.6 & 71.6 & 69.4 & 65.0 & 60.0 & 50.6 & 73.5 & 59.5{\scriptsize $\pm$0.3} & \textbf{73.7} & 78.6 & 43.8 & 78.0 & 68.5{\scriptsize $\pm$0.4} \\
         \midrule
         Translate-Test & - & 79.7 & \textbf{81.5} & - & 48.7 & 40.4 & 63.9 & 59.1 & 57.6 & 49.0 & 40.5 & 59.3 & 52.3{\scriptsize $\pm$0.4} & 67.1 & 76.5 & 54.7 & 74.3 & 68.1{\scriptsize $\pm$0.6} \\
         SDRRL & 81.6 & 78.8 & 80.9 & 80.4{\scriptsize $\pm$0.8} & \textbf{61.8} & 41.8 & 75.3 & 72.5 & \textbf{66.7} & 63.9 & 59.5 & 74.3 & 64.5{\scriptsize $\pm$0.5} & 72.6 & \textbf{79.7} & \textbf{69.3} & \textbf{78.3} & \textbf{75.0}{\scriptsize $\pm$0.3} \\
         SDRRL+CoT & 83.0 & 79.7 & 80.3 & 81.0{\scriptsize $\pm$0.7} & 56.3 & 39.9 & 72.0 & 69.3 & 62.1 & 57.2 & 47.7 & 70.1 & 59.3{\scriptsize $\pm$0.3} & 68.6 & 77.5 & 64.4 & 76.5 & 71.8{\scriptsize $\pm$0.5} \\
         Prompt Align & 81.5 & 80.0 & 80.0 & 80.5{\scriptsize $\pm$0.3} & 56.0 & 40.1 & 68.9 & 68.4 & 61.1 & 54.2 & 60.1 & 67.9 & 59.6{\scriptsize $\pm$0.9} & 63.5 & 73.3 & 59.1 & 76.1 & 68.0{\scriptsize $\pm$0.9} \\
         LIA & 83.0 & 80.6 & 81.4 & 81.7{\scriptsize $\pm$0.2} & 61.0 & \textbf{42.5} & \textbf{75.4} & \textbf{72.7} & 65.9 & \textbf{66.7} & \textbf{62.7} & \textbf{75.0} & \textbf{65.2}{\scriptsize $\pm$0.2} & 71.4 & 78.7 & 66.5 & 77.0 & 73.4{\scriptsize $\pm$0.3} \\
         \midrule
         \multicolumn{19}{l}{\textit{Qwen 3.5 9B}} \\
         \midrule
         Base & \textbf{86.2} & \textbf{84.4} & 83.0 & \textbf{84.5}{\scriptsize $\pm$0.4} & 65.3 & 36.7 & 77.6 & 75.8 & 71.2 & 68.3 & 61.0 & 77.0 & 66.6{\scriptsize $\pm$0.7} & 77.9 & 80.1 & 68.8 & 81.6 & 77.1{\scriptsize $\pm$0.6} \\
         \midrule
         Translate-Test & - & 83.1 & 84.1 & - & 59.5 & 37.5 & 71.5 & 64.4 & 64.0 & 62.1 & 45.7 & 72.3 & 59.6{\scriptsize $\pm$0.4} & 73.9 & 80.9 & 63.2 & 80.6 & 74.7{\scriptsize $\pm$0.1} \\
         SDRRL & 86.0 & 83.5 & 82.5 & 84.0{\scriptsize $\pm$0.5} & 68.0 & 48.0 & \textbf{80.3} & \textbf{78.6} & \textbf{72.8} & \textbf{72.9} & \textbf{72.0} & 74.9 & 70.9{\scriptsize $\pm$0.4} & \textbf{79.1} & \textbf{83.1} & \textbf{76.6} & \textbf{83.2} & \textbf{80.5}{\scriptsize $\pm$0.6} \\
         SDRRL+CoT & 84.8 & 83.1 & \textbf{84.2} & 84.0{\scriptsize $\pm$0.6} & 62.3 & 40.5 & 77.2 & 74.3 & 68.6 & 65.3 & 57.6 & 75.5 & 65.2{\scriptsize $\pm$0.4} & 74.4 & 80.7 & 70.3 & 82.0 & 76.8{\scriptsize $\pm$0.7} \\
         Prompt Align & 84.4 & 82.8 & 82.6 & 83.2{\scriptsize $\pm$0.5} & 62.9 & 44.1 & 75.9 & 73.8 & 68.3 & 64.9 & 69.5 & 74.6 & 66.8{\scriptsize $\pm$0.6} & 70.6 & 78.1 & 64.8 & 78.8 & 73.1{\scriptsize $\pm$0.4} \\
         LIA & 85.7 & 83.8 & 83.6 & 84.4{\scriptsize $\pm$0.4} & \textbf{68.7} & \textbf{48.7} & 80.0 & 78.4 & 71.8 & 72.2 & 70.5 & \textbf{78.5} & \textbf{71.1}{\scriptsize $\pm$0.4} & 75.4 & 82.8 & 71.0 & 82.0 & 77.8{\scriptsize $\pm$1.2} \\
         \bottomrule
    \end{tabular}
    }
    \caption{Per-language \textsc{Average}@4 scores on \textbf{AI2D} for each model \textbf{with reasoning}, with averages over the source, training target, and eval-only languages, $\pm$ the standard deviation over the four samples per question.}
    \label{tab:results_all_reasoning_ai2d}
\end{table*}

%% file: tables/all_reasoning_chartqapro.tex
\begin{table*}[tb!]
    \setlength{\tabcolsep}{3pt}
    \centering
    \resizebox{\textwidth}{!}{
    \begin{tabular}{l|c c c c | c c c c c c c c c | c c c c c }
    \toprule
         & \multicolumn{4}{|c|}{\textbf{Source}} & \multicolumn{9}{|c|}{\textbf{Target}} & \multicolumn{5}{|c}{\textbf{Eval-only}} \\
         & en & ru & zh & Avg & am & gn & gu & ne & sd & sw & ta & th & Avg & bn & hu & sa & sr & Avg \\
         \midrule
         \multicolumn{19}{l}{\textit{Qwen 3.5 2B}} \\
         \midrule
         Base & 53.0 & 48.5 & 45.0 & 48.9{\scriptsize $\pm$2.2} & 29.9 & 13.7 & 30.4 & 24.0 & 31.6 & 31.2 & 14.6 & 22.6 & 24.8{\scriptsize $\pm$0.4} & 31.5 & 43.3 & 19.3 & 43.2 & 34.3{\scriptsize $\pm$0.3} \\
         \midrule
         Translate-Test & - & 46.6 & 45.8 & - & 31.2 & \textbf{28.7} & 33.4 & 29.2 & 35.0 & \textbf{36.7} & 26.9 & 29.4 & 31.3{\scriptsize $\pm$0.5} & 32.1 & \textbf{46.6} & \textbf{26.9} & 45.3 & \textbf{37.7}{\scriptsize $\pm$1.0} \\
         SDRRL & 49.8 & 44.8 & 42.7 & 45.8{\scriptsize $\pm$1.0} & 29.8 & 23.4 & 36.1 & 32.2 & 34.6 & 36.0 & 28.4 & 31.0 & 31.4{\scriptsize $\pm$1.0} & 33.1 & 41.3 & 26.3 & 44.0 & 36.2{\scriptsize $\pm$0.7} \\
         SDRRL+CoT & \textbf{53.4} & \textbf{48.7} & \textbf{46.1} & \textbf{49.4}{\scriptsize $\pm$1.1} & \textbf{32.2} & 21.6 & 36.7 & 33.7 & \textbf{38.4} & 33.2 & 30.0 & 30.2 & 32.0{\scriptsize $\pm$0.8} & \textbf{34.1} & 42.5 & 26.2 & 46.0 & 37.2{\scriptsize $\pm$0.2} \\
         Prompt Align & 44.7 & 35.9 & 38.2 & 39.6{\scriptsize $\pm$0.4} & 22.9 & 16.8 & 29.1 & 27.0 & 24.9 & 26.7 & 25.4 & 26.3 & 24.9{\scriptsize $\pm$0.3} & 23.2 & 33.0 & 19.2 & 33.5 & 27.2{\scriptsize $\pm$0.3} \\
         LIA & 50.9 & 46.6 & 46.0 & 47.9{\scriptsize $\pm$0.9} & 31.1 & 23.1 & \textbf{37.3} & \textbf{35.4} & 34.6 & 35.1 & \textbf{31.5} & \textbf{36.4} & \textbf{33.1}{\scriptsize $\pm$0.3} & 31.8 & 42.4 & 26.6 & \textbf{46.2} & 36.7{\scriptsize $\pm$0.8} \\
         \midrule
         \multicolumn{19}{l}{\textit{Qwen 3.5 4B}} \\
         \midrule
         Base & 62.7 & 60.4 & 56.1 & 59.7{\scriptsize $\pm$0.5} & 50.3 & 19.3 & 49.0 & 48.9 & 50.5 & 48.6 & 34.8 & 45.2 & 43.3{\scriptsize $\pm$0.5} & 51.1 & 54.3 & 38.6 & 56.8 & 50.2{\scriptsize $\pm$0.3} \\
         \midrule
         Translate-Test & - & 60.1 & 54.8 & - & 44.7 & 23.6 & 46.8 & 43.7 & 47.6 & 50.8 & 32.0 & 41.8 & 41.4{\scriptsize $\pm$0.5} & 44.8 & 57.4 & 34.7 & 58.2 & 48.8{\scriptsize $\pm$0.9} \\
         SDRRL & \textbf{63.6} & \textbf{60.7} & 56.9 & \textbf{60.4}{\scriptsize $\pm$0.7} & 50.3 & \textbf{31.4} & \textbf{54.7} & 52.4 & 52.4 & \textbf{53.3} & 45.0 & 51.5 & \textbf{48.9}{\scriptsize $\pm$0.8} & \textbf{52.9} & \textbf{59.6} & \textbf{44.7} & \textbf{59.1} & \textbf{54.1}{\scriptsize $\pm$0.8} \\
         SDRRL+CoT & 63.0 & 58.5 & \textbf{59.4} & 60.3{\scriptsize $\pm$1.1} & 47.6 & 26.5 & 51.8 & 50.1 & \textbf{52.7} & 52.4 & 39.7 & 49.2 & 46.2{\scriptsize $\pm$0.2} & 47.4 & 57.1 & 43.4 & 58.8 & 51.7{\scriptsize $\pm$0.2} \\
         Prompt Align & 60.2 & 58.2 & 51.1 & 56.5{\scriptsize $\pm$0.6} & 42.8 & 25.6 & 46.4 & 45.7 & 47.0 & 45.4 & 41.9 & 46.4 & 42.6{\scriptsize $\pm$1.0} & 41.5 & 53.7 & 35.4 & 55.3 & 46.5{\scriptsize $\pm$0.8} \\
         LIA & 61.3 & 59.8 & 56.2 & 59.1{\scriptsize $\pm$0.5} & \textbf{50.6} & 29.2 & 52.1 & \textbf{54.0} & 52.1 & 50.8 & \textbf{45.8} & \textbf{51.8} & 48.3{\scriptsize $\pm$0.3} & 48.5 & 55.4 & 40.3 & 56.5 & 50.2{\scriptsize $\pm$0.8} \\
         \midrule
         \multicolumn{19}{l}{\textit{Qwen 3.5 9B}} \\
         \midrule
         Base & 66.3 & 61.1 & 60.1 & 62.5{\scriptsize $\pm$1.0} & 51.8 & 16.9 & 53.2 & 51.2 & 51.9 & 51.7 & 38.5 & 49.1 & 45.5{\scriptsize $\pm$0.8} & 51.4 & 56.7 & 45.7 & 59.9 & 53.4{\scriptsize $\pm$1.2} \\
         \midrule
         Translate-Test & - & 64.2 & 60.6 & - & 53.8 & 26.2 & 54.1 & 49.5 & 53.2 & 57.0 & 34.3 & 46.4 & 46.8{\scriptsize $\pm$0.2} & 50.7 & \textbf{61.4} & 40.6 & 62.3 & 53.8{\scriptsize $\pm$0.5} \\
         SDRRL & \textbf{66.9} & \textbf{64.8} & \textbf{61.3} & \textbf{64.3}{\scriptsize $\pm$0.9} & \textbf{57.6} & \textbf{34.9} & \textbf{59.1} & \textbf{60.7} & \textbf{56.7} & \textbf{57.5} & 51.9 & \textbf{56.8} & \textbf{54.4}{\scriptsize $\pm$0.5} & \textbf{56.2} & 61.2 & \textbf{54.6} & \textbf{64.1} & \textbf{59.0}{\scriptsize $\pm$0.8} \\
         SDRRL+CoT & 66.8 & 61.5 & 60.3 & 62.9{\scriptsize $\pm$1.4} & 54.5 & 30.9 & 57.8 & 57.1 & 54.4 & 55.6 & 46.8 & 54.0 & 51.4{\scriptsize $\pm$0.8} & 54.4 & 59.9 & 49.3 & 62.2 & 56.5{\scriptsize $\pm$0.8} \\
         Prompt Align & 62.8 & 61.6 & 57.9 & 60.8{\scriptsize $\pm$0.9} & 50.1 & 30.2 & 54.6 & 54.5 & 52.4 & 53.2 & 48.2 & 51.9 & 49.4{\scriptsize $\pm$0.5} & 50.7 & 58.6 & 42.8 & 59.0 & 52.8{\scriptsize $\pm$0.5} \\
         LIA & 63.2 & 62.6 & 59.5 & 61.8{\scriptsize $\pm$0.8} & 55.3 & 33.4 & 57.9 & 57.2 & 55.3 & 55.6 & \textbf{53.0} & 54.3 & 52.8{\scriptsize $\pm$0.6} & 53.0 & 57.2 & 47.4 & 61.3 & 54.7{\scriptsize $\pm$0.7} \\
         \bottomrule
    \end{tabular}
    }
    \caption{Per-language \textsc{Average}@4 scores on \textbf{ChartQAPro} for each model \textbf{with reasoning}, with averages over the source, training target, and eval-only languages, $\pm$ the standard deviation over the four samples per question.}
    \label{tab:results_all_reasoning_chartqapro}
\end{table*}

%% file: tables/all_noreasoning_mathvision.tex
\begin{table*}[tb!]
    \setlength{\tabcolsep}{3pt}
    \centering
    \resizebox{\textwidth}{!}{
    \begin{tabular}{l|c c c c | c c c c c c c c c | c c c c c }
    \toprule
         & \multicolumn{4}{|c|}{\textbf{Source}} & \multicolumn{9}{|c|}{\textbf{Target}} & \multicolumn{5}{|c}{\textbf{Eval-only}} \\
         & en & ru & zh & Avg & am & gn & gu & ne & sd & sw & ta & th & Avg & bn & hu & sa & sr & Avg \\
         \midrule
         \multicolumn{19}{l}{\textit{Qwen 3.5 2B}} \\
         \midrule
         Base & 10.9 & 11.9 & 12.0 & 11.6{\scriptsize $\pm$0.5} & 12.0 & 8.7 & 11.3 & 10.0 & 10.4 & 11.6 & 9.4 & 10.6 & 10.5{\scriptsize $\pm$0.2} & 10.5 & 10.2 & 10.0 & 11.3 & 10.5{\scriptsize $\pm$0.2} \\
         \midrule
         Translate-Test & - & 11.4 & 10.3 & - & 11.1 & 10.0 & 10.9 & 11.6 & 11.4 & 10.9 & 10.2 & 11.1 & 10.9{\scriptsize $\pm$0.2} & 10.2 & 11.0 & 11.7 & 10.9 & 10.9{\scriptsize $\pm$0.5} \\
         SDRRL & \textbf{14.3} & \textbf{14.9} & \textbf{14.8} & \textbf{14.7}{\scriptsize $\pm$0.2} & \textbf{12.9} & \textbf{13.3} & \textbf{14.6} & \textbf{13.9} & \textbf{13.4} & \textbf{14.0} & \textbf{13.2} & \textbf{14.5} & \textbf{13.7}{\scriptsize $\pm$0.5} & \textbf{15.0} & \textbf{13.9} & \textbf{12.8} & \textbf{15.3} & \textbf{14.3}{\scriptsize $\pm$1.1} \\
         SDRRL+CoT & 9.9 & 12.0 & 11.4 & 11.1{\scriptsize $\pm$0.0} & 11.6 & 11.4 & 11.4 & 12.5 & 12.0 & 12.4 & 11.1 & 11.1 & 11.7{\scriptsize $\pm$0.7} & 11.4 & 11.6 & 12.1 & 11.1 & 11.6{\scriptsize $\pm$0.7} \\
         Prompt Align & 9.5 & 11.8 & 11.5 & 10.9{\scriptsize $\pm$0.5} & 10.3 & 10.3 & 10.2 & 9.7 & 10.5 & 10.4 & 10.0 & 9.1 & 10.0{\scriptsize $\pm$0.2} & 10.2 & 10.2 & 10.7 & 10.2 & 10.3{\scriptsize $\pm$0.1} \\
         LIA & 11.2 & 11.5 & 11.9 & 11.5{\scriptsize $\pm$0.4} & 11.4 & 11.3 & 12.2 & 11.9 & 11.7 & 11.9 & 10.5 & 11.4 & 11.5{\scriptsize $\pm$0.3} & 11.6 & 10.0 & 11.4 & 12.3 & 11.4{\scriptsize $\pm$0.2} \\
         \midrule
         \multicolumn{19}{l}{\textit{Qwen 3.5 4B}} \\
         \midrule
         Base & 12.5 & 13.1 & 12.7 & 12.8{\scriptsize $\pm$0.5} & 14.4 & 9.9 & 11.0 & 10.6 & 10.0 & 11.0 & 9.7 & 12.6 & 11.1{\scriptsize $\pm$0.4} & 11.1 & 11.1 & 11.7 & 12.0 & 11.5{\scriptsize $\pm$0.7} \\
         \midrule
         Translate-Test & - & 13.0 & 13.7 & - & 12.1 & 10.9 & 11.8 & 12.0 & 12.1 & 12.8 & 11.2 & 12.7 & 11.9{\scriptsize $\pm$0.2} & 11.8 & 12.3 & 11.5 & 12.3 & 12.0{\scriptsize $\pm$0.5} \\
         SDRRL & \textbf{18.4} & \textbf{17.7} & \textbf{17.8} & \textbf{18.0}{\scriptsize $\pm$0.4} & \textbf{16.5} & \textbf{14.7} & \textbf{16.9} & \textbf{17.3} & \textbf{15.8} & \textbf{15.8} & \textbf{16.0} & \textbf{17.1} & \textbf{16.3}{\scriptsize $\pm$0.4} & \textbf{17.5} & \textbf{17.5} & \textbf{15.1} & \textbf{17.4} & \textbf{16.9}{\scriptsize $\pm$0.6} \\
         SDRRL+CoT & 11.7 & 11.8 & 13.3 & 12.3{\scriptsize $\pm$1.0} & 11.0 & 10.4 & 11.0 & 11.8 & 10.2 & 11.3 & 10.4 & 11.5 & 10.9{\scriptsize $\pm$0.1} & 11.1 & 12.7 & 10.6 & 9.8 & 11.1{\scriptsize $\pm$0.9} \\
         Prompt Align & 11.9 & 11.5 & 11.3 & 11.6{\scriptsize $\pm$0.6} & 11.1 & 10.1 & 11.5 & 11.9 & 11.0 & 11.4 & 11.6 & 12.2 & 11.3{\scriptsize $\pm$0.4} & 10.6 & 11.6 & 10.8 & 11.1 & 11.0{\scriptsize $\pm$0.4} \\
         LIA & 12.3 & 12.1 & 12.7 & 12.4{\scriptsize $\pm$0.4} & 12.6 & 13.7 & 12.7 & 12.5 & 11.8 & 12.1 & 13.2 & 12.5 & 12.6{\scriptsize $\pm$0.5} & 11.2 & 11.3 & 12.1 & 11.6 & 11.5{\scriptsize $\pm$0.7} \\
         \midrule
         \multicolumn{19}{l}{\textit{Qwen 3.5 9B}} \\
         \midrule
         Base & 15.2 & 13.4 & 15.0 & 14.5{\scriptsize $\pm$0.7} & 14.7 & 9.8 & 12.7 & 13.4 & 13.2 & 12.7 & 10.2 & 14.0 & 12.6{\scriptsize $\pm$0.2} & 14.1 & 12.5 & 11.1 & 13.6 & 12.8{\scriptsize $\pm$0.7} \\
         \midrule
         Translate-Test & - & 13.5 & 13.2 & - & 14.0 & 12.3 & 13.3 & 13.4 & 13.4 & 13.8 & 12.4 & 12.2 & 13.1{\scriptsize $\pm$0.3} & 12.5 & 13.5 & 12.7 & 14.4 & 13.3{\scriptsize $\pm$0.2} \\
         SDRRL & \textbf{23.6} & \textbf{21.7} & \textbf{23.2} & \textbf{22.8}{\scriptsize $\pm$0.5} & \textbf{20.2} & \textbf{15.9} & \textbf{20.7} & \textbf{19.6} & \textbf{21.2} & \textbf{18.5} & \textbf{18.9} & \textbf{20.6} & \textbf{19.4}{\scriptsize $\pm$0.4} & \textbf{19.7} & \textbf{21.8} & \textbf{19.0} & \textbf{22.7} & \textbf{20.8}{\scriptsize $\pm$1.0} \\
         SDRRL+CoT & 14.1 & 13.6 & 13.5 & 13.7{\scriptsize $\pm$0.1} & 12.4 & 11.7 & 12.3 & 12.9 & 12.1 & 12.1 & 11.3 & 12.0 & 12.1{\scriptsize $\pm$0.5} & 12.5 & 13.3 & 12.3 & 12.7 & 12.7{\scriptsize $\pm$0.9} \\
         Prompt Align & 13.7 & 11.7 & 13.1 & 12.8{\scriptsize $\pm$0.4} & 12.5 & 9.7 & 10.8 & 11.4 & 10.9 & 10.0 & 10.2 & 11.7 & 10.9{\scriptsize $\pm$0.3} & 12.2 & 12.4 & 10.9 & 11.9 & 11.8{\scriptsize $\pm$0.3} \\
         LIA & 14.6 & 14.9 & 15.3 & 15.0{\scriptsize $\pm$0.5} & 13.9 & 13.5 & 13.5 & 13.6 & 12.5 & 13.7 & 13.2 & 13.1 & 13.4{\scriptsize $\pm$0.2} & 13.9 & 11.8 & 12.7 & 14.7 & 13.3{\scriptsize $\pm$0.9} \\
         \bottomrule
    \end{tabular}
    }
    \caption{Per-language \textsc{Average}@4 scores on \textbf{MATH-Vision} for each model \textbf{without reasoning}, with averages over the source, training target, and eval-only languages, $\pm$ the standard deviation over the four samples per question.}
    \label{tab:results_all_noreasoning_mathvision}
\end{table*}

%% file: tables/all_noreasoning_scienceqa.tex
\begin{table*}[tb!]
    \setlength{\tabcolsep}{3pt}
    \centering
    \resizebox{\textwidth}{!}{
    \begin{tabular}{l|c c c c | c c c c c c c c c | c c c c c }
    \toprule
         & \multicolumn{4}{|c|}{\textbf{Source}} & \multicolumn{9}{|c|}{\textbf{Target}} & \multicolumn{5}{|c}{\textbf{Eval-only}} \\
         & en & ru & zh & Avg & am & gn & gu & ne & sd & sw & ta & th & Avg & bn & hu & sa & sr & Avg \\
         \midrule
         \multicolumn{19}{l}{\textit{Qwen 3.5 2B}} \\
         \midrule
         Base & \textbf{56.8} & 48.0 & 52.7 & 52.5{\scriptsize $\pm$0.7} & 36.6 & 35.9 & 40.0 & 36.6 & 37.6 & 41.2 & 35.8 & 37.3 & 37.6{\scriptsize $\pm$0.3} & 36.7 & 48.0 & 35.6 & 47.3 & 41.9{\scriptsize $\pm$0.4} \\
         \midrule
         Translate-Test & - & \textbf{51.4} & \textbf{53.2} & - & 37.3 & 41.9 & 46.2 & 42.3 & 43.2 & 47.6 & 37.7 & 44.7 & 42.6{\scriptsize $\pm$0.6} & 44.1 & \textbf{52.8} & 37.9 & 50.6 & 46.4{\scriptsize $\pm$0.7} \\
         SDRRL & 55.2 & 50.1 & 53.1 & \textbf{52.8}{\scriptsize $\pm$0.7} & \textbf{43.4} & \textbf{48.3} & \textbf{47.8} & \textbf{48.2} & \textbf{48.0} & \textbf{49.1} & \textbf{44.9} & \textbf{49.8} & \textbf{47.4}{\scriptsize $\pm$0.3} & \textbf{46.5} & 51.3 & \textbf{45.4} & \textbf{51.8} & \textbf{48.7}{\scriptsize $\pm$0.5} \\
         SDRRL+CoT & 56.2 & 47.9 & 50.8 & 51.6{\scriptsize $\pm$0.5} & 36.8 & 41.4 & 40.3 & 40.5 & 39.2 & 42.7 & 38.4 & 42.0 & 40.2{\scriptsize $\pm$1.1} & 39.2 & 46.4 & 36.9 & 45.8 & 42.1{\scriptsize $\pm$1.1} \\
         Prompt Align & 42.1 & 42.3 & 42.5 & 42.3{\scriptsize $\pm$0.7} & 37.3 & 40.7 & 36.2 & 37.7 & 38.7 & 41.4 & 36.9 & 38.3 & 38.4{\scriptsize $\pm$0.7} & 38.4 & 39.3 & 37.0 & 39.0 & 38.4{\scriptsize $\pm$0.7} \\
         LIA & 53.9 & 48.3 & 49.6 & 50.6{\scriptsize $\pm$0.7} & 38.4 & 45.1 & 45.2 & 44.2 & 42.3 & 46.3 & 40.8 & 44.9 & 43.4{\scriptsize $\pm$0.5} & 41.3 & 47.4 & 40.1 & 47.9 & 44.2{\scriptsize $\pm$0.7} \\
         \midrule
         \multicolumn{19}{l}{\textit{Qwen 3.5 4B}} \\
         \midrule
         Base & \textbf{68.9} & 62.7 & 63.9 & 65.2{\scriptsize $\pm$1.0} & 49.9 & 36.2 & 52.0 & 50.1 & 50.2 & 53.7 & 39.5 & 54.3 & 48.2{\scriptsize $\pm$0.2} & 52.3 & 62.6 & 36.6 & 60.2 & 52.9{\scriptsize $\pm$0.3} \\
         \midrule
         Translate-Test & - & \textbf{66.9} & \textbf{69.3} & - & 57.0 & 49.4 & 62.6 & 59.5 & 58.1 & 60.5 & 51.5 & 60.4 & 57.4{\scriptsize $\pm$0.5} & \textbf{63.3} & \textbf{67.8} & 51.2 & \textbf{67.8} & 62.5{\scriptsize $\pm$0.6} \\
         SDRRL & 68.1 & 65.9 & 66.4 & \textbf{66.8}{\scriptsize $\pm$1.4} & \textbf{60.1} & \textbf{56.3} & \textbf{64.7} & \textbf{63.1} & \textbf{62.0} & \textbf{62.9} & \textbf{58.7} & \textbf{63.5} & \textbf{61.4}{\scriptsize $\pm$0.2} & 62.6 & 66.1 & \textbf{58.9} & 66.1 & \textbf{63.4}{\scriptsize $\pm$1.0} \\
         SDRRL+CoT & 65.7 & 60.3 & 59.8 & 61.9{\scriptsize $\pm$0.4} & 47.1 & 48.3 & 52.8 & 50.3 & 50.2 & 53.5 & 43.9 & 53.8 & 50.0{\scriptsize $\pm$0.4} & 50.9 & 59.8 & 46.6 & 57.1 & 53.6{\scriptsize $\pm$0.6} \\
         Prompt Align & 58.5 & 54.5 & 57.9 & 57.0{\scriptsize $\pm$0.9} & 49.4 & 41.6 & 51.8 & 51.2 & 50.6 & 50.9 & 49.8 & 50.8 & 49.5{\scriptsize $\pm$0.4} & 45.5 & 54.9 & 45.3 & 51.8 & 49.4{\scriptsize $\pm$0.9} \\
         LIA & 67.1 & 60.2 & 64.1 & 63.8{\scriptsize $\pm$1.0} & 54.4 & 50.5 & 60.1 & 58.8 & 56.5 & 59.3 & 53.4 & 61.4 & 56.8{\scriptsize $\pm$0.5} & 51.7 & 61.6 & 51.8 & 60.3 & 56.4{\scriptsize $\pm$1.0} \\
         \midrule
         \multicolumn{19}{l}{\textit{Qwen 3.5 9B}} \\
         \midrule
         Base & \textbf{74.9} & 73.0 & 71.7 & 73.2{\scriptsize $\pm$0.4} & 57.4 & 40.5 & 63.1 & 56.9 & 63.3 & 62.7 & 48.8 & 62.9 & 57.0{\scriptsize $\pm$0.3} & 64.5 & 71.8 & 46.3 & 72.0 & 63.6{\scriptsize $\pm$0.4} \\
         \midrule
         Translate-Test & - & \textbf{74.3} & \textbf{73.1} & - & 65.3 & 56.0 & 69.6 & 66.1 & 68.6 & 68.4 & 57.8 & 68.6 & 65.0{\scriptsize $\pm$0.4} & 68.6 & \textbf{73.9} & 57.9 & \textbf{74.3} & 68.7{\scriptsize $\pm$0.5} \\
         SDRRL & 74.8 & 74.2 & 73.0 & \textbf{74.0}{\scriptsize $\pm$0.5} & \textbf{69.7} & \textbf{62.8} & \textbf{72.8} & \textbf{71.7} & \textbf{70.0} & \textbf{70.5} & \textbf{68.1} & \textbf{72.0} & \textbf{69.7}{\scriptsize $\pm$0.6} & \textbf{71.7} & 73.2 & \textbf{66.7} & 73.9 & \textbf{71.4}{\scriptsize $\pm$0.6} \\
         SDRRL+CoT & 72.9 & 69.1 & 70.0 & 70.7{\scriptsize $\pm$0.7} & 57.0 & 52.0 & 63.4 & 61.2 & 60.7 & 62.4 & 54.5 & 61.7 & 59.1{\scriptsize $\pm$0.2} & 64.2 & 67.4 & 56.6 & 68.3 & 64.1{\scriptsize $\pm$0.8} \\
         Prompt Align & 69.5 & 65.5 & 66.6 & 67.2{\scriptsize $\pm$0.2} & 58.0 & 56.6 & 64.4 & 63.3 & 59.3 & 60.8 & 59.3 & 63.6 & 60.6{\scriptsize $\pm$0.4} & 61.6 & 65.3 & 58.4 & 64.2 & 62.4{\scriptsize $\pm$0.6} \\
         LIA & 74.6 & 71.3 & 71.8 & 72.6{\scriptsize $\pm$0.8} & 65.9 & 59.7 & 70.3 & 67.8 & 67.0 & 65.0 & 63.5 & 68.7 & 66.0{\scriptsize $\pm$0.2} & 68.8 & 70.7 & 64.3 & 69.8 & 68.4{\scriptsize $\pm$0.2} \\
         \bottomrule
    \end{tabular}
    }
    \caption{Per-language \textsc{Average}@4 scores on \textbf{ScienceQA} for each model \textbf{without reasoning}, with averages over the source, training target, and eval-only languages, $\pm$ the standard deviation over the four samples per question.}
    \label{tab:results_all_noreasoning_scienceqa}
\end{table*}

%% file: tables/all_noreasoning_ai2d.tex
\begin{table*}[tb!]
    \setlength{\tabcolsep}{3pt}
    \centering
    \resizebox{\textwidth}{!}{
    \begin{tabular}{l|c c c c | c c c c c c c c c | c c c c c }
    \toprule
         & \multicolumn{4}{|c|}{\textbf{Source}} & \multicolumn{9}{|c|}{\textbf{Target}} & \multicolumn{5}{|c}{\textbf{Eval-only}} \\
         & en & ru & zh & Avg & am & gn & gu & ne & sd & sw & ta & th & Avg & bn & hu & sa & sr & Avg \\
         \midrule
         \multicolumn{19}{l}{\textit{Qwen 3.5 2B}} \\
         \midrule
         Base & 48.2 & 48.0 & \textbf{51.5} & 49.2{\scriptsize $\pm$0.7} & 28.5 & 24.6 & 30.2 & 25.1 & 30.4 & 29.9 & 24.8 & 26.4 & 27.5{\scriptsize $\pm$0.5} & 27.2 & 34.6 & 25.0 & 35.5 & 30.6{\scriptsize $\pm$0.3} \\
         \midrule
         Translate-Test & - & 46.8 & 48.8 & - & 28.7 & 26.7 & 31.5 & 31.4 & 34.8 & 33.0 & 25.5 & 35.0 & 30.8{\scriptsize $\pm$0.4} & 31.8 & \textbf{41.8} & 28.2 & \textbf{44.3} & 36.5{\scriptsize $\pm$0.4} \\
         SDRRL & \textbf{50.3} & \textbf{48.1} & 50.6 & \textbf{49.6}{\scriptsize $\pm$0.9} & \textbf{32.4} & \textbf{30.8} & \textbf{40.3} & \textbf{42.0} & \textbf{37.9} & \textbf{38.5} & \textbf{35.6} & \textbf{40.9} & \textbf{37.3}{\scriptsize $\pm$0.2} & \textbf{39.2} & 41.7 & \textbf{34.7} & 43.7 & \textbf{39.8}{\scriptsize $\pm$0.1} \\
         SDRRL+CoT & 49.3 & 44.5 & 49.8 & 47.9{\scriptsize $\pm$0.2} & 28.9 & 28.7 & 31.4 & 31.8 & 31.2 & 29.5 & 27.1 & 32.3 & 30.1{\scriptsize $\pm$0.4} & 33.5 & 34.2 & 30.0 & 35.9 & 33.4{\scriptsize $\pm$0.7} \\
         Prompt Align & 32.2 & 35.4 & 32.6 & 33.4{\scriptsize $\pm$0.8} & 26.3 & 26.7 & 26.4 & 27.8 & 27.9 & 29.5 & 25.6 & 28.4 & 27.3{\scriptsize $\pm$0.4} & 28.7 & 27.3 & 26.9 & 29.6 & 28.1{\scriptsize $\pm$0.4} \\
         LIA & 47.2 & 44.1 & 46.2 & 45.8{\scriptsize $\pm$0.6} & 27.5 & 28.0 & 35.2 & 36.8 & 33.5 & 32.4 & 32.4 & 37.6 & 32.9{\scriptsize $\pm$0.4} & 35.0 & 34.7 & 31.8 & 33.4 & 33.7{\scriptsize $\pm$0.9} \\
         \midrule
         \multicolumn{19}{l}{\textit{Qwen 3.5 4B}} \\
         \midrule
         Base & 60.0 & 57.0 & 58.9 & 58.6{\scriptsize $\pm$0.6} & 37.5 & 24.5 & 40.7 & 40.5 & 39.7 & 38.0 & 27.1 & 43.2 & 36.4{\scriptsize $\pm$0.7} & 43.0 & 54.9 & 24.3 & 53.4 & 43.9{\scriptsize $\pm$0.6} \\
         \midrule
         Translate-Test & - & 61.0 & 59.3 & - & 39.6 & 29.4 & 45.4 & 42.8 & 45.0 & 38.6 & 30.5 & 43.3 & 39.3{\scriptsize $\pm$0.5} & 48.3 & 57.8 & 36.7 & 56.9 & 49.9{\scriptsize $\pm$0.5} \\
         SDRRL & \textbf{62.5} & \textbf{62.6} & \textbf{62.2} & \textbf{62.4}{\scriptsize $\pm$0.5} & \textbf{47.7} & \textbf{33.9} & \textbf{58.1} & \textbf{54.7} & \textbf{52.2} & \textbf{50.2} & \textbf{47.2} & \textbf{56.8} & \textbf{50.1}{\scriptsize $\pm$0.2} & \textbf{54.4} & \textbf{60.1} & \textbf{49.4} & \textbf{60.2} & \textbf{56.0}{\scriptsize $\pm$0.2} \\
         SDRRL+CoT & 59.3 & 54.7 & 55.3 & 56.4{\scriptsize $\pm$0.9} & 37.4 & 29.7 & 45.8 & 43.6 & 39.7 & 36.5 & 30.3 & 44.5 & 38.4{\scriptsize $\pm$0.4} & 43.3 & 55.3 & 39.9 & 50.2 & 47.2{\scriptsize $\pm$0.7} \\
         Prompt Align & 53.0 & 47.9 & 48.6 & 49.8{\scriptsize $\pm$1.4} & 39.4 & 28.8 & 44.2 & 44.5 & 40.8 & 38.4 & 40.6 & 41.1 & 39.7{\scriptsize $\pm$0.6} & 37.7 & 48.7 & 37.9 & 43.9 & 42.0{\scriptsize $\pm$0.5} \\
         LIA & 60.3 & 55.9 & 58.9 & 58.4{\scriptsize $\pm$0.7} & 42.8 & 30.5 & 51.0 & 49.0 & 45.8 & 44.5 & 43.9 & 51.9 & 44.9{\scriptsize $\pm$0.3} & 43.9 & 55.3 & 43.0 & 54.0 & 49.0{\scriptsize $\pm$0.7} \\
         \midrule
         \multicolumn{19}{l}{\textit{Qwen 3.5 9B}} \\
         \midrule
         Base & 67.8 & 61.7 & 64.1 & 64.5{\scriptsize $\pm$0.3} & 41.7 & 24.8 & 50.2 & 45.1 & 48.5 & 44.5 & 31.6 & 50.4 & 42.1{\scriptsize $\pm$0.3} & 52.5 & 64.2 & 35.7 & 59.8 & 53.1{\scriptsize $\pm$0.4} \\
         \midrule
         Translate-Test & - & 65.8 & 65.3 & - & 46.9 & 30.2 & 56.1 & 51.7 & 53.3 & 49.4 & 37.1 & 59.0 & 48.0{\scriptsize $\pm$0.7} & 56.5 & \textbf{66.0} & 49.7 & 63.8 & 59.0{\scriptsize $\pm$0.8} \\
         SDRRL & \textbf{70.0} & \textbf{68.1} & \textbf{67.6} & \textbf{68.6}{\scriptsize $\pm$1.0} & \textbf{54.5} & \textbf{38.8} & \textbf{62.8} & \textbf{62.9} & \textbf{57.4} & \textbf{58.9} & 55.2 & \textbf{63.8} & \textbf{56.8}{\scriptsize $\pm$0.6} & \textbf{62.4} & 65.7 & \textbf{57.8} & \textbf{65.6} & \textbf{62.8}{\scriptsize $\pm$0.6} \\
         SDRRL+CoT & 66.1 & 62.2 & 63.6 & 64.0{\scriptsize $\pm$0.5} & 43.2 & 32.3 & 52.4 & 49.8 & 48.1 & 44.6 & 38.6 & 50.6 & 44.9{\scriptsize $\pm$0.6} & 51.8 & 61.0 & 48.7 & 59.0 & 55.1{\scriptsize $\pm$0.5} \\
         Prompt Align & 63.8 & 60.2 & 62.6 & 62.2{\scriptsize $\pm$0.4} & 43.9 & 34.0 & 53.4 & 54.0 & 47.7 & 48.8 & 50.8 & 53.0 & 48.2{\scriptsize $\pm$0.4} & 47.5 & 58.5 & 47.7 & 57.2 & 52.7{\scriptsize $\pm$0.7} \\
         LIA & 68.2 & 63.4 & 64.0 & 65.2{\scriptsize $\pm$0.6} & 50.6 & 35.3 & 60.4 & 59.3 & 51.5 & 53.4 & \textbf{56.4} & 60.4 & 53.4{\scriptsize $\pm$0.6} & 54.0 & 63.2 & 52.6 & 62.1 & 58.0{\scriptsize $\pm$1.0} \\
         \bottomrule
    \end{tabular}
    }
    \caption{Per-language \textsc{Average}@4 scores on \textbf{AI2D} for each model \textbf{without reasoning}, with averages over the source, training target, and eval-only languages, $\pm$ the standard deviation over the four samples per question.}
    \label{tab:results_all_noreasoning_ai2d}
\end{table*}

%% file: tables/all_noreasoning_chartqapro.tex
\begin{table*}[tb!]
    \setlength{\tabcolsep}{3pt}
    \centering
    \resizebox{\textwidth}{!}{
    \begin{tabular}{l|c c c c | c c c c c c c c c | c c c c c }
    \toprule
         & \multicolumn{4}{|c|}{\textbf{Source}} & \multicolumn{9}{|c|}{\textbf{Target}} & \multicolumn{5}{|c}{\textbf{Eval-only}} \\
         & en & ru & zh & Avg & am & gn & gu & ne & sd & sw & ta & th & Avg & bn & hu & sa & sr & Avg \\
         \midrule
         \multicolumn{19}{l}{\textit{Qwen 3.5 2B}} \\
         \midrule
         Base & 22.6 & 21.3 & 18.9 & 20.9{\scriptsize $\pm$1.0} & 21.6 & 9.4 & 15.1 & 11.3 & 13.3 & 13.3 & 8.8 & 9.3 & 12.8{\scriptsize $\pm$0.4} & 14.7 & 18.4 & 14.9 & 17.1 & 16.3{\scriptsize $\pm$0.3} \\
         \midrule
         Translate-Test & - & 23.0 & 22.1 & - & \textbf{23.9} & 21.1 & 20.1 & \textbf{21.0} & \textbf{23.6} & \textbf{23.5} & \textbf{22.0} & 20.6 & \textbf{22.0}{\scriptsize $\pm$0.1} & \textbf{20.9} & \textbf{23.6} & 22.7 & \textbf{23.1} & \textbf{22.6}{\scriptsize $\pm$0.8} \\
         SDRRL & \textbf{25.7} & 21.9 & 21.3 & 23.0{\scriptsize $\pm$0.8} & 19.2 & 19.2 & \textbf{22.1} & 19.7 & 20.7 & 21.6 & 20.4 & 17.8 & 20.1{\scriptsize $\pm$0.3} & 19.1 & 20.0 & 19.4 & 22.6 & 20.3{\scriptsize $\pm$1.0} \\
         SDRRL+CoT & 25.5 & 19.8 & 20.2 & 21.8{\scriptsize $\pm$0.9} & 15.2 & \textbf{26.3} & 19.2 & 15.1 & 22.7 & 18.4 & 18.1 & 15.9 & 18.9{\scriptsize $\pm$0.4} & 15.4 & 19.7 & 20.0 & 18.6 & 18.4{\scriptsize $\pm$0.7} \\
         Prompt Align & 16.5 & 15.3 & 14.6 & 15.5{\scriptsize $\pm$0.8} & 13.8 & 11.7 & 15.0 & 12.9 & 15.4 & 17.1 & 13.1 & 18.5 & 14.7{\scriptsize $\pm$0.7} & 15.2 & 13.9 & 19.0 & 18.1 & 16.6{\scriptsize $\pm$0.8} \\
         LIA & 23.6 & \textbf{24.1} & \textbf{22.7} & \textbf{23.5}{\scriptsize $\pm$0.8} & 21.8 & 13.5 & 20.6 & \textbf{21.0} & 19.5 & 20.0 & 20.0 & \textbf{21.1} & 19.7{\scriptsize $\pm$0.4} & 20.8 & 18.5 & \textbf{25.0} & 21.0 & 21.3{\scriptsize $\pm$0.4} \\
         \midrule
         \multicolumn{19}{l}{\textit{Qwen 3.5 4B}} \\
         \midrule
         Base & \textbf{36.3} & 33.5 & 29.6 & 33.1{\scriptsize $\pm$1.1} & 28.9 & 15.2 & 27.7 & 30.5 & 24.2 & 26.2 & 22.4 & 27.1 & 25.3{\scriptsize $\pm$0.4} & 26.0 & 31.0 & 19.4 & 32.2 & 27.2{\scriptsize $\pm$0.6} \\
         \midrule
         Translate-Test & - & \textbf{35.6} & 32.0 & - & 28.3 & 21.0 & \textbf{31.4} & 28.5 & 30.0 & 30.3 & 24.9 & 28.8 & 27.9{\scriptsize $\pm$0.5} & 29.9 & \textbf{33.7} & 27.5 & \textbf{34.5} & \textbf{31.4}{\scriptsize $\pm$0.6} \\
         SDRRL & 34.8 & 33.4 & \textbf{32.7} & \textbf{33.6}{\scriptsize $\pm$0.9} & \textbf{29.0} & \textbf{26.3} & \textbf{31.4} & \textbf{31.3} & \textbf{30.6} & \textbf{30.6} & \textbf{29.9} & \textbf{29.6} & \textbf{29.9}{\scriptsize $\pm$0.3} & \textbf{30.0} & 31.4 & \textbf{30.3} & 32.6 & 31.1{\scriptsize $\pm$0.5} \\
         SDRRL+CoT & 34.4 & 34.4 & 29.9 & 32.9{\scriptsize $\pm$1.4} & 27.9 & 23.3 & 29.0 & 29.2 & 28.3 & 28.0 & 23.4 & 28.7 & 27.2{\scriptsize $\pm$0.2} & \textbf{30.0} & 29.6 & 28.4 & 33.5 & 30.3{\scriptsize $\pm$0.5} \\
         Prompt Align & 31.6 & 29.5 & 25.8 & 29.0{\scriptsize $\pm$1.3} & 24.6 & 20.7 & 27.1 & 27.3 & 26.9 & 25.5 & 23.4 & 27.3 & 25.4{\scriptsize $\pm$0.4} & 26.7 & 28.7 & 23.4 & 29.1 & 27.0{\scriptsize $\pm$0.6} \\
         LIA & 34.0 & 29.2 & 29.5 & 30.9{\scriptsize $\pm$1.4} & 26.7 & 25.6 & 29.3 & 29.8 & 28.0 & 25.7 & 25.5 & 27.4 & 27.3{\scriptsize $\pm$0.5} & 27.8 & 29.4 & 27.7 & 30.6 & 28.9{\scriptsize $\pm$0.6} \\
         \midrule
         \multicolumn{19}{l}{\textit{Qwen 3.5 9B}} \\
         \midrule
         Base & \textbf{41.6} & 36.6 & 35.8 & 38.0{\scriptsize $\pm$0.6} & 26.9 & 9.8 & 28.0 & 28.7 & 29.1 & 31.2 & 16.4 & 30.9 & 25.1{\scriptsize $\pm$0.5} & 28.5 & 30.9 & 27.4 & 34.6 & 30.3{\scriptsize $\pm$0.7} \\
         \midrule
         Translate-Test & - & \textbf{40.0} & \textbf{37.2} & - & \textbf{35.1} & 25.3 & 37.0 & 34.9 & 34.2 & \textbf{36.2} & 28.8 & 33.1 & 33.1{\scriptsize $\pm$0.2} & 35.8 & 35.5 & 29.1 & 38.4 & 34.7{\scriptsize $\pm$0.7} \\
         SDRRL & \textbf{41.6} & 39.0 & \textbf{37.2} & \textbf{39.3}{\scriptsize $\pm$0.7} & 34.9 & \textbf{29.2} & \textbf{37.8} & \textbf{37.2} & \textbf{37.7} & 35.6 & \textbf{33.7} & \textbf{36.4} & \textbf{35.3}{\scriptsize $\pm$0.4} & \textbf{36.9} & \textbf{39.2} & \textbf{35.2} & \textbf{39.8} & \textbf{37.8}{\scriptsize $\pm$0.3} \\
         SDRRL+CoT & 40.6 & 37.4 & 36.7 & 38.2{\scriptsize $\pm$1.0} & 31.8 & 25.5 & 35.7 & 34.5 & 33.8 & 32.5 & 31.9 & 31.9 & 32.2{\scriptsize $\pm$0.9} & 34.8 & 33.5 & 32.8 & 35.1 & 34.1{\scriptsize $\pm$1.2} \\
         Prompt Align & 38.3 & 34.5 & 30.8 & 34.5{\scriptsize $\pm$0.1} & 30.3 & 21.1 & 31.6 & 32.1 & 28.9 & 28.0 & 30.1 & 28.2 & 28.8{\scriptsize $\pm$0.3} & 32.0 & 31.6 & 26.8 & 31.6 & 30.5{\scriptsize $\pm$1.1} \\
         LIA & 39.1 & 35.1 & 35.7 & 36.6{\scriptsize $\pm$0.7} & 33.2 & 28.8 & 36.1 & 35.3 & 35.0 & 34.5 & 33.6 & 32.9 & 33.7{\scriptsize $\pm$0.4} & 34.4 & 34.2 & 31.9 & 35.7 & 34.1{\scriptsize $\pm$0.9} \\
         \bottomrule
    \end{tabular}
    }
    \caption{Per-language \textsc{Average}@4 scores on \textbf{ChartQAPro} for each model \textbf{without reasoning}, with averages over the source, training target, and eval-only languages, $\pm$ the standard deviation over the four samples per question.}
    \label{tab:results_all_noreasoning_chartqapro}
\end{table*}